\documentclass[letterpaper]{article}
\usepackage[preprint]{aaai2027}  
\usepackage[hyphens]{url}
\usepackage{graphicx}
\usepackage{natbib}
\usepackage{caption}
\usepackage{amsmath}
\usepackage{placeins}
\usepackage{algorithm}
\usepackage{algpseudocode}
\usepackage{xcolor}
\usepackage{multirow}
\usepackage{enumitem}

\title{Selective Tool-Context Calibration for MCP Agents}
\author{%
    Toshiaki Sota, Mitsuhiro Nakayama, Takehiko Yamaguchi, Michiaki Tatsubori
}
\affiliations{%
    IBM
}

\begin{document}

\maketitle

\begin{abstract}
Zero-intervention Model Context Protocol deployments expose the full tool pool with
original descriptions, but small open-weight LLMs struggle with
large distracting pools, and full-pool prompting is costly or
infeasible. We study \emph{selective} tool-context calibration for
frozen small LLMs: a training-free, accuracy-only \emph{calibration
gate} replaces an axis's fixed default only when the calibrated
choice's advantage is statistically supported out-of-fold
(query-level lower confidence bound, nested leave-one-case-out). On
extended MCPToolBench++ (685 tools; pools 32--256; eight local small
LLMs), the verdict is asymmetric: the \emph{retriever configuration}
(dense, lexical, hybrid fusion, local-LLM query expansion),
selectable by gold-tool recall without target-LLM generations,
passes, while generation-based \emph{context-assembly} calibration
(retrieval depth $K$, description variant $v$) fails at every
granularity, also post hoc under a uniformly re-authored corpus.
\end{abstract}

\section{Introduction}

A common baseline for deploying agents built on the Model Context
Protocol~\cite{Anthropic:2024:MCP} is to expose every available tool
with its original description and let the model choose. We call this
\textbf{Full-Pool(as-is)}: the zero-intervention reference, which
never drops the gold tool when the pool fits -- but is expensive,
does not scale, and can overload small open-weight LLMs with
distractors. That model class, constrained by hardware, latency, or
compliance, is exactly where tool selection often
struggles~\cite{Shen+:EMNLP24:WeakToolLearners}.

An offline calibration step can help: select, before deployment,
the \emph{tool-context policy} $\pi = (R, K, v)$ of a \emph{frozen}
small LLM -- the retriever configuration $R$ (dense, lexical,
hybrid fusion, local-LLM query expansion), the retrieval depth $K$,
and the description variant $v$. But the axes are not equal. $R$
can be selected by gold-tool recall on a small calibration set --
\emph{no target-LLM generations} -- while $(K, v)$ requires
generation-based validation, the expensive part of the budget. We
therefore propose \textbf{selective tool-context calibration}:
every axis has a calibrator and a fixed default, and a
\emph{calibration gate} adopts the calibrated choice only when its
advantage is statistically supported out-of-fold within the
calibration window
(query-level lower confidence bound, nested leave-one-case-out;
Section~\ref{sec:methodology}). The gate does not avoid evaluating
candidate axes; its job is to keep unsupported calibrated choices
from displacing robust fixed defaults at deployment. Since prior evaluations on
MCPToolBench++~\cite{Fan+:2025:MCPToolBench++} cap pool sizes at
$\sim$32, understating real-world distractor load, we ask, at scale
and under honest statistics:
\textbf{(RQ1)}~which axes of the tool context clear the gate --
and does the verdict hold on data no decision ever touched?
\textbf{(RQ2)}~can the calibrated pipeline replace Full-Pool
prompting where Full-Pool fits, at what cost, and does it extend to
where Full-Pool cannot go?
\textbf{(RQ3)}~once calibrated, what binds the remaining errors, and
is the gain confined to weak models or shared by the strongest small
models practitioners would actually deploy?

We answer on an extended benchmark -- MCPToolBench++ augmented with
600 ToolBench distractors~\cite{Qin+:2024:ToolLLM} to a de-duplicated
685-tool repository, pools of 32--256 tools, and \textbf{eight small
open-weight LLMs} from five vendors -- under a hardened
protocol:\footnote{All appendices referenced in this paper are in
the supplementary appendices that follow the references.}
every deployed choice predates failure analysis or is selected on
the calibration window alone (evaluation-informed candidates
excluded by rule, and the gate reads nothing beyond the calibration
window; Section~\ref{sec:methodology}); headline contrasts are
measured on a \textbf{96-query held-out window} never used to
select or tune any deployed choice, with case-cluster and two-way
bootstrap intervals
throughout.

Our contributions are:
(1)~\emph{selective calibration} as a framework: per-axis
training-free calibrators plus an accuracy-only gate that rejects
calibration without sufficient evidence; here the \emph{adopted}
axis is selectable with no target-LLM generations (evaluating --
and rejecting -- the context-assembly axes still requires
target-model validation), no step invokes a proprietary LLM (query
expansion and the audit's re-authoring run on one local 4B model),
and the deployed descriptions are pre-existing assets from an
earlier experimental cycle -- not shipped with the public benchmark
-- whose authoring provenance the audit quantifies;
(2)~an asymmetric, held-out-checked answer to RQ1: the gate
adopts retrieval calibration and rejects context-assembly
calibration at every granularity, and the held-out window
supports both verdicts -- macro Pass@1 $+0.057$ (case-cluster CI
$[+0.025, +0.094]$), nominally significant on all eight models with
the gain growing with pool size, versus at most $+0.007$
\emph{observed} for
$(K, v)$ calibration, with a controlled re-authoring ablation
showing $\sim$3/4 of the apparent variant gain does not persist
under uniform authoring -- provenance, not style alone (pure
presentation effect: $+0.009$);
(3)~evidence that, on a development-window reference, no difference
from zero-intervention Full-Pool is detected at $3.6{\times}$ lower
prompt cost, and that the lift persists with query-level
significance in a four-model stress test on the fixed 685-tool
registry where Full-Pool is
impossible (RQ2), with residual failures dominated by argument
mismatches (RQ3);
(4)~release of code, configs, the uniform variant corpus, and all
generation logs.

\section{Related Work}

Training-free tool use has a substantial prior literature
\cite{Qin+:2024:Survey-ToolLearning}. In-context
learning~\cite{Brown+:NeurIPS-20:FewShotLearners} enables LLMs to use
tools without parameter updates;
Toolformer~\cite{Schick+:NeurIPS23:Toolformer} and
LaMDA~\cite{thoppilan2022lamda} embed tool use through fine-tuning,
while ReAct~\cite{yao2023react} and ART~\cite{Paranjape+:2023:ART}
compose reasoning and action without fine-tuning, and
LATM~\cite{Cai+:ICLR-24:LLMToolMaker} has the model author its own
tools. Our work is training-free in the same spirit but focuses on
the \emph{tool context} -- which tools, in what form, at what
retrieval depth -- rather than reasoning patterns.

At scale, HuggingGPT~\cite{Shen+:NeurIPS-23:HuggingGPT} retrieves
tools by embedding similarity, and \citet{Hsieh+:2023:ToolDoc} show
description quality strongly affects zero-shot performance,
motivating our description-variant axis.
ToolLLM~\cite{Qin+:2024:ToolLLM} introduces ToolBench (16k+ APIs);
we use ToolBench-derived tools \emph{as distractors} to scale the
candidate pool of MCPToolBench++~\cite{Fan+:2025:MCPToolBench++}
from 87 to 685 without changing task semantics. Complementary work
tackles tool selection via hierarchical
self-reflection~\cite{Du+:2024:AnyTool},
benchmarking~\cite{Huang+:2024:MetaTool}, and function-calling
fine-tuning~\cite{Liu+:2024:ToolACE}. We differ in being
training-free and targeting deployment-grade small open-weight LLMs.

Recent work targets our axes directly:
EasyTool~\cite{Yuan+:NAACL25:EasyTool} rewrites heterogeneous tool
documentation into concise instructions, improving selection while
cutting token cost; ToolRet~\cite{Shi+:ACL25:ToolRet} benchmarks
tool retrieval over a 43k-tool corpus and finds even strong IR
models wanting; and PORTS~\cite{Molfetta+:EMNLP25:PORTS} trains a
retriever against preference signals from a frozen downstream LLM.
These works each strengthen one axis; we propose no new retriever
or authoring method, asking instead whether an axis's calibrated
choice should replace a strong fixed default at all, under one
out-of-fold criterion applied uniformly across axes.

Within the MCP ecosystem itself, MCP~\cite{Anthropic:2024:MCP}
standardizes tool integration, and recent benchmarks reveal
persistent challenges:
MCP-Universe~\cite{Luo+:2025:MCPUniverse} reports GPT-5 reaches only
$43.72\%$ success across six domains, and
MCP-Bench~\cite{Wang+:2025:MCPBench} evaluates multi-step tasks; we
focus on the single-step, high-distractor regime, an important
deployment shape for MCP routing.

Methodologically, our components are individually standard --
hybrid sparse--dense
retrieval~\cite{Robertson+:2009:BM25,Cormack+:SIGIR09:RRF}, query
expansion, validation-based configuration selection. Selecting a
configuration on a validation set is classical model selection; what
tool-context studies typically do not ask is whether each axis's
calibrated choice is \emph{worth deploying at all} against a fixed
default, under an explicit out-of-fold criterion. Prompt- and pipeline-optimization frameworks
such as DSPy~\cite{Khattab+:ICLR24:DSPy} likewise optimize every
exposed knob and report the winner, leaving adopt-or-reject
decisions implicit. Our contribution is that study
design: a gate with leave-one-case-out scoring restricted to the
calibration window, candidate hygiene that excludes
evaluation-informed variants by rule, a controlled decomposition of
a positive-looking axis into provenance and effect, and a held-out
evaluation that confirms the deployed-policy contrasts and is
consistent with both verdicts on a large mixed registry -- a
combination that, to our knowledge, prior tool-retrieval work does
not provide.

\section{Methodology}
\label{sec:methodology}

Given a query $q$ and a tool repository $\mathcal{T}$ whose tools
each expose a name, a description, and a JSON Schema, the agent must
emit one call $\hat{c} = (\hat{t}, \hat{a})$; it counts as correct
(Pass@1) when $\hat{t}$ string-matches the gold tool name and
$\hat{a}$ \emph{exactly} equals the gold argument object -- no type
coercion, no omitted defaults -- so Pass@1 lower bounds semantic
correctness (Appendix~\ref{sec:appendix-metrics}). Presenting all of
$\mathcal{T}$ as-is fails to scale: for non-trivial $|\mathcal{T}|$
the prompt exceeds the context budget, and even when it fits,
distractors degrade selection~\cite{Hsieh+:2023:ToolDoc}.

We operate on the \textbf{tool-context policy}
$\pi = (R, K, v)$: the retriever configuration $R$, the retrieval
depth $K$, and the description variant $v$. \emph{Selective}
tool-context calibration does not optimize every axis. Each axis has
an offline calibrator and a fixed default; a calibrated choice
replaces the default only when a \emph{calibration gate} finds its
advantage statistically supported out-of-fold on the calibration
window. Nothing is fine-tuned, and
nothing at runtime depends on proprietary LLMs.

\paragraph{Retrieval axis (generation-free calibrator).} We select
$R$ among dense ranking, BM25~\cite{Robertson+:2009:BM25}, their
reciprocal-rank fusion~\cite{Cormack+:SIGIR09:RRF}, and local-LLM
query expansion, by \emph{gold-tool recall} on the calibration
partition averaged over the deployed depths -- no target-LLM
generations needed, though a small local LLM (Gemma~3~4B) rewrites
each query once ($0.5$--$1.1$\,s per \emph{unique} query, cached
thereafter, so deployments serving novel queries pay it per call).
Candidate hygiene is enforced by rule: any candidate whose design
was informed by evaluation-side observations is excluded
\emph{a priori}; the deployed expansion prompt predates all failure
analysis (a later, evaluation-informed rewording is reported, and
excluded, in Appendix~\ref{sec:appendix-retrieval-calib}). Among the
admissible candidates, calibration recall selects hybrid fusion over
the expanded query -- a choice that is budget-robust: re-run on five
disjoint windows at $n{=}8$--$64$ it recurs in 25/30 cells, every
exception is a near-tied ($\leq 0.02$) calibrated alternative, and
plain dense retrieval never wins a cell
(Appendix~\ref{sec:appendix-ncal-sens}).

\paragraph{Context-assembly axes (generation-based calibrator).} A
configuration is a pair $(K, v)$, $K \in \mathcal{K} = \{3, 10\}$
the retrieval depth and
$v \in \mathcal{V} = \{\texttt{as-is},\,\texttt{concise},\,\texttt{rich}\}$
the description variant, so
$\mathcal{C} = \mathcal{K} \times \mathcal{V}$, $|\mathcal{C}|{=}6$.
The two-point grid ($K{=}3$: heavy filtering; $K{=}10$: the
\texttt{num\_ctx}{=}8192 ceiling) holds the per-scenario budget at
$|\mathcal{C}|\,n_{\text{cal}}{=}96$ generations
(Appendix~\ref{sec:appendix-k-rationale}). Variants are pre-computed
per tool and frozen before calibration
(Appendix~\ref{sec:appendix-prompts}); authoring them predates this
study and is not among its contributions, and the rewrites were
generated from tool schemas and descriptions alone, without access
to any evaluation query or outcome. Neither axis is a \emph{pure} presentation
intervention: $K$ is a retrieval depth, and since tool embeddings
are keyed on the variant text, changing $v$ re-ranks retrieval too
(eval-window R@10 spans $0.760$--$0.802$ across variants under dense
retrieval). We therefore call $\mathcal{C}$ the
\emph{context-assembly} axes, contrasted with the
\emph{retriever-configuration} axis $R$. The calibrator selects
$(K, v)$ at one of four granularities: \textbf{glob}ally, per
\textbf{model}, per \textbf{unit} (scenario
$u = (m, P, d)$: model, pool size, distractor type), or
\textbf{hier}archically -- per-unit choices kept only when their
calibration lead over the per-model winner exceeds the one-case
noise floor $1/n_{\text{cal}}$
(sweep: Appendix~\ref{sec:hier_backoff}, diagnostic only). The fixed
default is $c_0 = (K_0, v_0) = (10, \texttt{concise})$, fixed during
development before any held-out contact: $K_0{=}10$ is the context
ceiling and $v_0$ the strongest development-cycle static.

\paragraph{The calibration gate.} A calibrated choice $\hat{c}$
replaces the axis default $c_0$ only when
\begin{equation}
\label{eq:gate}
\mathrm{LCB}_q\!\left[\widehat{A}(\hat{c}) - \widehat{A}(c_0)\right]
> \tau,
\end{equation}
where $\widehat{A}$ is the axis's \emph{gate score}, $\mathrm{LCB}_q$
the query-level (case-cluster bootstrap) lower confidence bound, and
$\tau \geq 0$ a threshold that can absorb the one-shot calibration
spend (Appendix~\ref{sec:appendix-algo} quantifies break-even query
volumes); a cost-aware extension would add a
$\lambda[\mathrm{Cost}(c_0) - \mathrm{Cost}(\hat{c})]$ term, which
we do not evaluate. We deploy the zero-margin, accuracy-only
instantiation $\tau{=}0$: adoption requires a strictly positive
query-level lower bound on the accuracy advantage. Selection and
gating use distinct scores: candidates are picked by a
\emph{selection score} $S_a$ -- gold recall for $R$; function-name
accuracy for $(K, v)$ (the selection objective below) -- while the
gate score $\widehat{A}$ is Pass@1 for $(K, v)$ and, for $R$, gold
recall again -- a generation-free upstream \emph{surrogate}, so the
retrieval verdict is a hypothesis whose end-to-end value the
held-out window must confirm (RQ1a). The gate is \emph{not} a
budget saver: every candidate is still evaluated on the calibration
window; what it prevents is unsupported calibrated choices
displacing the default at deployment. Because each axis's
calibrator selects on the same window the gate must score, the gate
estimates the advantage \emph{out-of-fold} by nested
leave-one-case-out cross-validation within the calibration window:
for each held-out calibration case, the axis's selection (by
$S_a$) -- the retriever-candidate choice as well as the $(K, v)$
choice -- is re-run on the remaining cases and the selected
configuration is scored with $\widehat{A}$ against $c_0$ on the
excluded one. The gate therefore
consumes no data beyond the calibration window
(Algorithm~\ref{alg:gate}; verdicts: Table~\ref{tab:gate}; full
CIs and a multiplicity check: Appendix~\ref{sec:appendix-gate}).

\begin{algorithm}[t]
\caption{Selective tool-context calibration}
\label{alg:gate}
\begin{algorithmic}[1]
\Require calibration window $D_{\text{cal}}$; per axis: candidates,
default, selection score $S$, gate score $\widehat{A}$. $R$:
$\mathcal{R}$, dense, $S{=}\widehat{A}{=}$ gold recall. $(K, v)$:
$\mathcal{C}$ at granularity $g$, $c_0$, $S{=}$ fn-name accuracy,
$\widehat{A}{=}$ Pass@1
\For{each axis $a$}
  \For{each case $c \in D_{\text{cal}}$}
    \Comment{nested leave-one-case-out}
    \State $\hat{c}_{-c} \gets$ axis-$a$ selection by $S_a$ on
      $D_{\text{cal}} \setminus \{c\}$
    \State $\delta_c \gets \widehat{A}(\hat{c}_{-c}; c) -
      \widehat{A}(c_0^{(a)}; c)$
      \Comment{scored only on the excluded case}
  \EndFor
  \State adopt calibrated $a$ iff
    $\mathrm{LCB}_q[\{\delta_c\}] > \tau$
    \Comment{Eq.~\ref{eq:gate}; $\tau{=}0$}
\EndFor
\State deploy $\pi^{*}$: adopted axes re-selected on all of
  $D_{\text{cal}}$; rejected axes at their defaults
\State confirm $\pi^{*}$ \emph{once} on the held-out window
  \Comment{prospective; here the gate postdates this step}
\end{algorithmic}
\end{algorithm}

\label{sec:selection_objective}%
\paragraph{Windows and selection objective.} To prevent leakage, a
deterministic round-robin ordering over the six subjects is sliced
into disjoint windows: calibration ($o{=}27$, $n{=}16$; the only
window any calibrator or the gate may read), a 24-query development
window ($o{=}43$) used while building the system, and a
\textbf{96-query held-out window} ($o{=}67$; 16 per subject) touched
only for the final confirmatory measurements
(Appendix~\ref{sec:appendix-inventory}). Within each unit the
context-assembly calibrator scores every $(K, v) \in \mathcal{C}$
and picks
$\arg\max_{(K,v)} \textsc{FnNameAcc}(D_{\text{cal}}; u, K, v)$ --
the selection score $S_{(K,v)}$ used inside the gate's folds --
tie-broken on argument-correctness, invalid-call rate, and latency:
fn-name accuracy rather than Pass@1, which is sparser at
$n_{\text{cal}}{=}16$ and selects more noisily
(Appendix~\ref{sec:obj_robust}). Embeddings come from
\texttt{nomic-embed-text}~\cite{Nussbaum+:2024:Nomic} served locally
by Ollama; pseudocode and calibration cost ($96$ generations per
scenario; $\sim$4\,h on Apple M4 Pro for all 64) are in
Appendix~\ref{sec:appendix-algo}.

\paragraph{Deployed policies.} Applying the gate to our benchmark
adopts the retrieval calibrator and rejects every context-assembly
granularity (Section~\ref{sec:experiments}, RQ1). We name the
resulting policies: \textbf{R-Calib} -- the gate's output and our
recommended deployment: calibrated retriever, fixed default
$(K_0, v_0)$; \textbf{CA-Calib} -- generation-based $(K, v)$
calibration at a stated granularity, evaluated as a comparison;
\textbf{Full Calib} -- calibrated retriever plus CA-Calib (hier),
i.e.\ the pipeline had the gate adopted everything, reported as an
ablation; and \textbf{Full-Pool($v$)} -- the zero-intervention
baseline presenting all tools under variant $v$. When no curated
descriptions are available (the zero-intervention native setting),
the recommended policy instantiates as R-Calib(as-is): calibrated
retriever over native descriptions, measured directly in the
matched-description
comparison (Table~\ref{tab:fullpool_compact}) and the
fixed-registry as-is arm
(Appendix~\ref{sec:appendix-fixed-registry}). The gate itself was
formalized only after the development cycle and after the held-out
measurements had been inspected: its inputs are restricted to the
calibration window, and both deployment candidates (R-Calib and
Full Calib), with all their settings, were fixed and measured
before it was formulated -- so the held-out contrasts of the
deployed policies are confirmatory, while held-out agreement with
the gate's verdicts is a consistency check, not a pre-registered
test of the gate rule (protocol ledger:
Appendix~\ref{sec:appendix-ledger}).

\section{Experiments}
\label{sec:experiments}

We extend MCPToolBench++~\cite{Fan+:2025:MCPToolBench++} (subjects:
Browser, File System, Finance, Map, Pay, Search) with 600 ToolBench
distractors~\cite{Qin+:2024:ToolLLM} to a de-duplicated
\textbf{685-tool} pool; candidate pools span
$P \in \{32, 64, 128, 256\}$ under two strategies
(Appendix~\ref{sec:appendix-pool}). We evaluate eight small
open-weight LLMs (4--8.8B, five vendors;
Appendix~\ref{sec:reproducibility}) via Ollama
(\texttt{temperature=0}, \texttt{format=json\_schema}).
\textbf{R-Calib} is the gate's output and the deployed policy;
\textbf{Full Calib} (adding CA-Calib hier) is the ablation, within
$0.010$ of R-Calib on every window measured (two-way CIs straddling
zero). The \emph{scalable baseline} is
dense retrieval with the same fixed default -- measurable on every
window, model, and pool size (the ``dense'' columns throughout);
Full-Pool(as-is) is the zero-intervention reference where context
permits, and Full-Pool(\texttt{concise}) the strongest
context-feasible reference, subject to the RQ1b authoring caveat.
Headline contrasts are measured on
the \textbf{96-query held-out window}
(Appendix~\ref{sec:appendix-inventory}) with case-cluster and
two-way bootstrap intervals
(Appendix~\ref{sec:appendix-bootstrap}); the Full-Pool references,
which need \texttt{num\_ctx=16384}, exist on the 24-query
development window over an \textbf{evaluated four-model subset}
($P{\leq}64$; the 8B models are omitted for compute budget, not
context; Appendix~\ref{sec:appendix-alltools}).

\begin{table}[t]
\centering\footnotesize
\setlength{\tabcolsep}{2.5pt}
\begin{tabular}{l|l|r|r|l}
\hline
\textbf{Axis (calibrated choice)} & \textbf{$\widehat{A}$} &
\textbf{$\hat{\Delta}$} & \textbf{LCB$_q$} & \textbf{Verdict} \\
\hline
$R$: hybrid+qx over dense & recall & $+.087$ & $+.025$ & calibrate \\
$(K,v)$: glob             & Pass@1 & $-.014$ & $-.080$ & default \\
$(K,v)$: per-model        & Pass@1 & $+.022$ & $-.029$ & default \\
$(K,v)$: per-unit         & Pass@1 & $+.029$ & $-.010$ & default \\
$(K,v)$: hier             & Pass@1 & $+.021$ & $-.028$ & default \\
\hline
\end{tabular}

\caption{\textbf{RQ1: gate verdicts on the calibration window}
(Eq.~\ref{eq:gate}, $\tau{=}0$; every row is nested
leave-one-case-out -- the retriever-candidate and $(K,v)$
selections are re-run per fold and never score their own cases).
Only the retrieval axis clears the accuracy-only gate, surviving a
Holm correction over the five gate comparisons; every
context-assembly granularity fails at query level. Full CIs:
Appendix~\ref{sec:appendix-gate}.}
\label{tab:gate}
\end{table}

\begin{table}[t]
\centering\footnotesize
\setlength{\tabcolsep}{2.5pt}
\begin{tabular}{l|rr|r|c}
\hline
\textbf{Model} & \textbf{dense} & \textbf{calib.} & \textbf{$\Delta$} & \textbf{case CI} \\
\hline
Qwen 3 (4B)       & 0.440 & 0.507 & $+0.066$ & $[+.031,+.108]$ \\
DeepSeek-R1-D (8B)& 0.409 & 0.474 & $+0.065$ & $[+.025,+.111]$ \\
Qwen 3 (8B)       & 0.478 & 0.542 & $+0.064$ & $[+.025,+.107]$ \\
Llama 3.1 (8B)    & 0.496 & 0.559 & $+0.062$ & $[+.026,+.104]$ \\
Granite 4.1 (8.8B)& 0.466 & 0.527 & $+0.061$ & $[+.022,+.104]$ \\
Gemma 4 (e4B)     & 0.523 & 0.574 & $+0.051$ & $[+.009,+.099]$ \\
Gemma 3 (4B)      & 0.346 & 0.392 & $+0.046$ & $[+.007,+.087]$ \\
Qwen 3.5 (4B)     & 0.445 & 0.486 & $+0.040$ & $[+.005,+.081]$ \\
\hline
\textbf{Macro (R-Calib)} & 0.451 & \textbf{0.507} & $\boldsymbol{+0.057}$ & $[+.025,+.094]$ \\
\hline
\end{tabular}

\caption{\textbf{RQ1a: retrieval-axis lift on the held-out window}
(96 queries, macro Pass@1, dense $\to$ calibrated retrieval,
R-Calib under the curated \texttt{cn} default -- descriptions
identical on both sides). Per-model deltas are case-cluster bootstrap CIs; all
eight models are nominally significant individually. The lift grows
with pool size ($+0.037$ at $P{=}32$ to $+0.073$ at $P{=}256$) and
cuts upstream retrieval misses from $17.3\%$ to $7.3\%$ of rows.}
\label{tab:stage1_lift}
\end{table}

\paragraph{RQ1a: the retrieval axis passes the gate and pays,
confirmatorily.} On the calibration window, the nested gate selects
hybrid dense+BM25 fusion over a locally expanded query in \emph{all
16 folds} and estimates a $+0.087$ out-of-fold gold-recall advantage
over dense, query-level LCB $+0.025 > 0$ (bootstrap $p<10^{-3}$;
Table~\ref{tab:gate}) -- so the gate adopts it, with no target-LLM
generations. Recall is an upstream surrogate, not the end metric,
so this verdict is a hypothesis the held-out window must test
end-to-end. It passes: R-Calib rises from $0.451$ to $0.507$ macro
Pass@1, $+0.057$,
case-cluster CI $[+0.025, +0.094]$, two-way $[+0.025, +0.094]$
(Table~\ref{tab:stage1_lift}). The lift is positive on all six
subjects and -- nominally -- significant on all eight models
individually, including current deployment-grade choices
(Qwen~3~4B $+0.066$, Qwen~3~8B $+0.064$, Granite~4.1 $+0.061$).
Every deployed choice predates evaluation contact and the window was
never used to select or tune anything -- hence \emph{confirmatory}
for the deployed policies; the later-formalized gate
retrospectively reaches the same adoption
(Section~\ref{sec:methodology}).

\begin{table}[t]
\centering\footnotesize
\setlength{\tabcolsep}{2pt}
\resizebox{\columnwidth}{!}{%
\begin{tabular}{l|rr|rr}
\hline
& \multicolumn{2}{c|}{\textbf{dense}} & \multicolumn{2}{c}{\textbf{calibrated}} \\
\textbf{Policy (8 models)} & \textbf{P@1} & \textbf{Tok.} & \textbf{P@1} & \textbf{Tok.} \\
\hline
Default $(10,\texttt{cn})$ [{=}\,\textbf{R-Calib}] & 0.4505 & 2{,}274 & \textbf{0.5075} & 2{,}554 \\
$+$ CA-Calib hier [{=}\,Full Calib]  & 0.4575 & 2{,}116 & 0.5130 & 2{,}328 \\
\hline
CA-Calib value & \multicolumn{2}{c|}{$+.007$ $[+.000,+.014]$} &
                 \multicolumn{2}{c}{$+.006$ $[-.011,+.020]$} \\
\hline
\multicolumn{5}{l}{\emph{4-model uniform-variant statics (calibrated retriever):}} \\
as-is / \texttt{concise\_u} / \texttt{rich\_u} &
\multicolumn{4}{c}{$0.4453$ / $0.4574$ / $0.4730$} \\
\hline
\end{tabular}}

\caption{\textbf{RQ1b: held-out policies} (96 queries, 8 models;
case-cluster CIs). CA-Calib's value over the fixed default is
bounded within $[-.011, +.020]$ at query level in both regimes;
the two-way CIs include zero in both ($[-.001,+.019]$ dense,
$[-.015,+.025]$ calibrated), consistent with the gate's rejection.
The uniform-variant statics feed
the variant audit (Table~\ref{tab:variant_audit}).}
\label{tab:heldout_policies}
\end{table}

\begin{table}[t]
\centering\footnotesize
\setlength{\tabcolsep}{2pt}
\begin{tabular}{l|r|r}
\hline
\textbf{Arm} & \textbf{Pass@1} & \textbf{R@10} \\
\hline
as-is                              & 0.4453 & 0.848 \\
prompt=\texttt{concise\_u}, index=as-is & 0.4541 & 0.848 \\
\texttt{concise\_u}                & 0.4574 & 0.882 \\
\texttt{rich\_u}                   & 0.4730 & 0.902 \\
original \texttt{concise} (asymmetric) & 0.4896 & 0.927 \\
\hline
\end{tabular}

\caption{\textbf{RQ1b: uniform re-authoring audit} (held-out
window, four 4B models, calibrated retriever, Top-10). The original
\texttt{concise}'s $+0.044$ over as-is (case CI $[+.017,+.073]$)
shrinks to $+0.012$ (CI includes zero) under uniform authoring;
holding the retrieval index at as-is isolates a pure presentation
effect of $+0.009$ (retrieval-side share $+0.003$). Details:
Appendix~\ref{sec:appendix-variant-audit}.}
\label{tab:variant_audit}
\end{table}

\paragraph{RQ1b: the context-assembly axes fail the accuracy-only
gate -- and the held-out window agrees.} Under leave-one-case-out
scoring, no
$(K, v)$ granularity's advantage over the fixed default clears zero
at query level (LCBs $-0.080$ to $-0.010$;
Table~\ref{tab:gate}). Deploying CA-Calib anyway would have bought
no supported \emph{accuracy} gain under the most conservative
resampling: its largest observed advantage over the default on the
held-out window is $+0.007$ macro, with two-way intervals including
zero in both regimes (the dense-regime unit and case intervals sit
marginally above it; Table~\ref{tab:heldout_policies}). The gate is accuracy-only: it
rejects CA-Calib because its accuracy gain is unsupported, not
because CA-Calib is Pareto-dominated. Calib-hier's $K{=}3$-leaning
selections cut prompt
tokens by $9\%$ (held-out) to $33\%$ (development window) at
statistically indistinguishable accuracy, a cost dimension the
accuracy-only gate does not score -- a throughput-sensitive
deployment may prefer Full Calib, and a cost-aware gate (the
$\lambda$ extension of Eq.~\ref{eq:gate}) is future work. The variant axis itself largely
dissolves under controlled re-authoring
(Table~\ref{tab:variant_audit}): the original variants were authored
asymmetrically (gold tools by a proprietary-LLM rewrite, distractors
by mechanical templating), and regenerating both variants for
\emph{all} 685 tools with one frozen prompt on a local 4B model
shows $\sim$3/4 of the apparent \texttt{concise} gain does not
persist -- a mix of the authoring asymmetry and author-quality
effects (bounded in
Appendix~\ref{sec:appendix-variant-audit}), not \texttt{concise}
style alone; under uniform authoring the ordering stabilizes
(\texttt{rich\_u} $>$ \texttt{concise\_u}). Nor does the rejection
hinge on the provenance-strengthened default: re-run under the
uniform corpus (four models, 3{,}072 generations), the gate again
rejects every granularity against the two strong uniform defaults,
while against the weak zero-intervention as-is default every
granularity \emph{clears} it -- the gate detects real headroom
rather than rejecting unconditionally
(Table~\ref{tab:gate_uniform};
Appendix~\ref{sec:appendix-gate-uniform}). On this registry
family the deployment rule is asymmetric: calibrate the retriever
-- no target-LLM generations, and it helps or is neutral for every
model tested -- and, for accuracy-first deployment, leave $(K, v)$
at a \emph{strong} fixed default: against weak native descriptions
the gate does find headroom, but the global switch captures it
(Table~\ref{tab:gate_uniform}'s glob row is its largest), so the
value lies in one static upgrade, not finer-grained calibration.

\begin{table}[t]
\centering
\scriptsize
\setlength{\tabcolsep}{1.5pt}
\resizebox{\columnwidth}{!}{%
\begin{tabular}{l|rc|rc|rc}
\hline
& \multicolumn{2}{c|}{\textbf{vs $(10, \texttt{rich\_u})$}}
& \multicolumn{2}{c|}{\textbf{vs $(10, \texttt{concise\_u})$}}
& \multicolumn{2}{c}{\textbf{vs $(10, \texttt{as-is})$}} \\
\textbf{Granularity} & $\hat{\Delta}$ & \textbf{case CI}
& $\hat{\Delta}$ & \textbf{case CI}
& $\hat{\Delta}$ & \textbf{case CI} \\
\hline
glob  & $+.043$ & $[-.008,+.094]$ & $+.014$ & $[-.033,+.061]$ & $+.127$ & $[+.039,+.217]$ \\
model & $+.025$ & $[-.018,+.068]$ & $-.004$ & $[-.043,+.037]$ & $+.109$ & $[+.021,+.203]$ \\
unit  & $+.010$ & $[-.059,+.062]$ & $-.020$ & $[-.055,+.012]$ & $+.094$ & $[+.016,+.180]$ \\
hier  & $+.027$ & $[-.016,+.070]$ & $-.002$ & $[-.041,+.037]$ & $+.111$ & $[+.025,+.203]$ \\
\hline
\end{tabular}}
\caption{\textbf{RQ1b: uniform-corpus gate re-run} (four 4B
models, calibration window, LOO). Every granularity fails against
both strong uniform defaults and \emph{clears} against the
zero-intervention as-is default -- the gate detects headroom, not
noise. Details: Appendix~\ref{sec:appendix-gate-uniform}.}
\label{tab:gate_uniform}
\end{table}

\begin{table}[t]
\centering\footnotesize
\setlength{\tabcolsep}{3pt}
\begin{tabular}{l|r|r|r}
\hline
\textbf{Method} & \textbf{Pass@1} & \textbf{Tokens} & \textbf{Lat.\,(s)} \\
\hline
Full-Pool (as-is)   & 0.505 & 10{,}812 & 26.2 \\
R-Calib (as-is)     & 0.482 & 3{,}300 & 7.6 \\
Full-Pool (concise) & \textbf{0.557} & 9{,}530  & 22.2 \\
\textbf{R-Calib} (deployed, \texttt{cn}) & 0.513 & 2{,}981 & 6.7 \\
Full Calib          & 0.503 & \textbf{2{,}011} & \textbf{5.1} \\
\hline
\end{tabular}

\caption{\textbf{RQ2: vs.\ Full-Pool} (development window,
evaluated four-model subset, $P{\leq}64$; all rows measured
directly). \emph{Matched descriptions}: R-Calib(as-is) -- the same
representation as the zero-intervention reference, isolating
retrieval filtering -- shows no detected difference from FP(as-is)
($-0.023$; unit, case, and two-way CIs all include zero) at
$3.3{\times}$ fewer tokens. The deployed R-Calib(\texttt{cn}) is
$+0.008$ vs.\ FP(as-is) (CIs include zero) at
$3.6{\times}$/$3.9{\times}$ lower cost; Full Calib is cheapest
($5.4{\times}$/$5.1{\times}$), indistinguishable from R-Calib
($+0.010$). R-Calib trails FP(concise) by $0.044$ (unit CI
$[-.070,-.018]$; case and two-way include zero) -- an edge that may
partly reflect the asymmetrically authored \texttt{concise}
variant (Table~\ref{tab:variant_audit}); the FP-brittle
Gemma~3~4B gains $+0.104$. Latencies are target-LLM generation
only; a novel query additionally pays one $0.81$\,s expansion
call, cached thereafter.}
\label{tab:fullpool_compact}
\end{table}

\paragraph{RQ2: replacing Full-Pool, and going beyond it.}
Where Full-Pool fits, the deployed policy matches the
zero-intervention deployment directly: R-Calib, run on the reference
window, is within noise of Full-Pool(as-is) at a fraction of its
cost, the comparison holds under \emph{matched} descriptions
(R-Calib(as-is) $-0.023$, all CIs include zero -- retrieval
filtering alone), and the Full-Calib ablation replicates the
picture (Table~\ref{tab:fullpool_compact}); the strongest Full-Pool variant
retains a $0.044$ edge that query-level intervals cannot confirm --
an edge that plausibly inherits the RQ1b authoring-provenance
effect, though
we did not re-run Full-Pool under uniform variants to verify. Where
Full-Pool does not fit, the pipeline keeps working: at $P{\geq}128$
every variant overflows even \texttt{num\_ctx=16384}, and against
the fixed 685-tool registry -- no per-case pools at all --
calibrated retrieval lifts Pass@1 by $+0.060$/$+0.070$
(as-is/\texttt{concise}; four models), case and two-way CIs
excluding zero
(Appendix~\ref{sec:appendix-fixed-registry}). Absolute levels drop
there while the lift grows.

\begin{table}[t]
\centering\footnotesize
\setlength{\tabcolsep}{4pt}
\begin{tabular}{l|rrrr|r}
\hline
\textbf{Regime} & \textbf{retr.} & \textbf{sel.} & \textbf{arg.} &
\textbf{fmt.} & \textbf{pass} \\
\hline
dense      & .173 & .075 & .301 & .000 & .451 \\
calibrated & .073 & .105 & .313 & .001 & .507 \\
\hline
\end{tabular}

\caption{\textbf{RQ3: held-out failure decomposition} (share of all
rows, R-Calib, 8 models; \emph{retr.}\ gold not retrieved,
\emph{sel.}\ wrong tool, \emph{arg.}\ wrong arguments, \emph{fmt.}\
unparsable). Retrieval calibration cuts upstream misses by more
than half while argument errors, unchanged, become the dominant
mode.}
\label{tab:heldout_failures}
\end{table}

\paragraph{RQ3: what binds after calibration, and for whom.}
With the retriever calibrated, upstream misses fall to $7.3\%$ of
rows while argument errors hold at $31.3\%$ -- dominant by
$3\times$ (selection errors: $10.5\%$;
Table~\ref{tab:heldout_failures}). Starkest on Pay: gold recall is
$1.000$ in every regime and window, yet Pass@1 stays below $0.06$,
with $99\%$ of failures argument mismatches under our strict
exact-match grading (Appendix~\ref{sec:appendix-metrics}, which
lower-bounds semantic correctness). And the gains are shared, not
weak-model-only: every model in the census gains
$+0.040$--$+0.066$, nominally significant per model
(Table~\ref{tab:stage1_lift}). Retrieval calibration is a
floor-raiser across the class; the next target is argument
generation.

\FloatBarrier
\section{Conclusion}

Which axes of a frozen small LLM's tool context reward calibration
with a supported accuracy gain? Selective calibration turns that
question into a measured deployment decision: adopt an axis's
calibrated choice only when its advantage over a fixed default
survives out-of-fold scrutiny on
the calibration window. On the evaluated registry family the gate's verdict is
asymmetric, and the held-out window supports it: the
\emph{retriever configuration}, selectable offline by gold recall
alone, lifts held-out macro Pass@1 by $+0.057$ (case and two-way
CIs exclude zero), nominally significant on all eight small LLMs
and growing with distractor load; the \emph{context-assembly} axes
fail the accuracy-only gate at every granularity -- against the
development default and strong re-authored defaults alike -- add at
most $+0.007$ \emph{observed} accuracy when deployed anyway
(unsupported under two-way intervals, though the
hierarchical variant does cut prompt tokens), and most of the
apparent variant gain dissolves under uniform re-authoring. On its development-window reference we
detect no difference from zero-intervention Full-Pool at
$3.6{\times}$ lower prompt cost; beyond its context limit the lift
persists. The negative half of the verdict
is as much the contribution as the positive half: unselective
adoption would have deployed per-model and per-scenario choices
with no supported accuracy gain. The largest remaining error mass is argument
generation, below the selection layer.

\section*{Limitations}

\paragraph{Single-step setting.}
We evaluate single-turn tool calling: one query produces one tool call.
Real agentic workflows chain multiple invocations whose order and
arguments depend on intermediate results, a regime exercised by
multi-step benchmarks such as MCP-Bench~\cite{Wang+:2025:MCPBench}.
Extending per-scenario selection to multi-step settings introduces
credit-assignment concerns we leave to future work.

\paragraph{Cross-model census.}
Eight small open-weight LLMs from five vendors (4--8.8B) exclude
larger and proprietary models. All eight show nominally significant
retrieval-axis gains under the deployed policy (no
multiple-comparison correction; under the Full-Calib ablation one
model, Llama~3.1~8B, is not individually significant), but at
$n{=}8$ any boundary claim about \emph{which} models benefit most
remains coarse.

\paragraph{Full-Pool coverage.}
The Full-Pool comparison exists only on the 24-query development
window and the evaluated four-model subset ($P{\leq}64$); the 8B
models were omitted for compute budget, not context
(Appendix~\ref{sec:appendix-alltools}). R-Calib (in both
description settings) and Full Calib are measured on that window;
the no-difference conclusion holds for each ($+0.008$, $-0.023$,
and $-0.003$ vs.\ Full-Pool(as-is), all CIs including zero).
Conclusions about
Full-Pool-versus-calibrated therefore generalize only to small-pool,
small-model deployments, and our intervals support ``no detected
difference,'' not equivalence under a pre-registered margin.

\paragraph{Source mixing leaves measurable tells.}
Gold tools come from MCPToolBench++ and distractors mostly from
ToolBench, and the mixture is separable by surface cues: every
distractor name contains a `\texttt{\_\_}' package prefix (600/600
vs.\ 0/87 gold); the embedding text carries a per-source category
label; and the distractors' as-is descriptions include a provenance
prefix added by our conversion. Because different retrievers exploit
surface features differently, such cues could in principle interact
with the retriever contrast itself, so we measured it: stripping all
three cues on the fixed registry \emph{lowers dense recall}
($0.635 \to 0.573$) while leaving the calibrated retriever almost
unchanged ($0.708 \to 0.719$), i.e.\ the cues favored the baseline:
the \emph{recall-level} lift is conservative with respect to this
confound ($+0.073$ raw vs.\ $+0.146$ normalized R@10;
Appendix~\ref{sec:appendix-fixed-registry}). We did not re-run
generations on the normalized registry, so the Pass@1-level contrast
inherits this only indirectly. Absolute Pass@1 levels
are still likely inflated relative to a homogeneous registry, and
wrong selections favor gold-source-style names ($74\%$ vs.\ a
$49\%$ prompt share).

\paragraph{Description variants: authoring residue.}
The original \texttt{concise}/\texttt{rich} variants were authored
asymmetrically (gold: proprietary-LLM rewrite; distractors:
mechanical templates); in our uniform re-authoring control
$\sim$3/4 of their apparent gain does not persist -- a mix of this
asymmetry and author-quality effects
(Appendix~\ref{sec:appendix-variant-audit}). The uniform variants
have their own residue: one frozen prompt and one local authoring
model (no prompt or model sweep), English normalization of
originally multilingual descriptions (the benchmark contains Chinese
queries), and a bounded but unresolved confound between the
authoring asymmetry and authoring-model quality ($+0.017$ macro). A
self-preference check for the authoring model was negative.
Finally, every calibrated granularity (global, per-model, per-unit,
hierarchical) is domain-agnostic: an exploratory, post-hoc slice of
the held-out window suggests domain-heterogeneous headroom --
uniform re-authoring consistently helps Search and hurts Finance on
every model tested -- which the 16-case calibration window
($\sim$3 cases per domain) cannot resolve; gating a
\emph{per-domain} variant policy on a larger calibration window is
future work (no per-domain claim is made; see the volatility caveat
below).

\paragraph{Calibration budget and window position.}
Retrieval-axis selection is stable across calibration budgets and
windows (Appendix~\ref{sec:appendix-ncal-sens}), but CA-Calib's
$(K, v)$ selection at $n_{\text{cal}}{=}16$ is quantised in $1/16$
increments and mostly backs off to coarse choices; its specific
selections and realised prompt cost vary across windows
(Appendix~\ref{sec:appendix-cal-ablation}). The one-shot calibration
spend is repaid only above the break-even query volumes quantified
in Appendix~\ref{sec:appendix-algo}.

\paragraph{Gate formalization and scope.}
The gate (Eq.~\ref{eq:gate}) was formalized \emph{after} the
development cycle and after the held-out measurements had been
inspected: its inputs are restricted to the calibration
window and both deployment candidates predate held-out contact
(Appendix~\ref{sec:appendix-ledger}), but the gate itself was not
pre-registered, and we evaluate only the zero-margin, accuracy-only
instantiation ($\tau{=}0$) on one benchmark family. Its verdicts
are estimates from 16 calibration cases; a positive
context-assembly effect smaller than that resolution would be
missed. Three further limits. The gate is applied \emph{once}, to
one mixed registry family: cross-registry adaptivity -- the gate
reaching different verdicts on different deployments -- is
untested, and on this registry a deployer could reach nearly the
same endpoint by simply fixing hybrid+expansion, which never loses
to dense in any sensitivity cell. The retrieval verdict scores an
upstream surrogate (gold recall), not the end metric; its
end-to-end value is confirmed only on this benchmark's held-out
window. And the context-assembly rejection was first established against
the development-selected default $(10, \texttt{concise})$, whose
strength partly reflects the authoring asymmetry the audit reveals;
the uniform-corpus re-run
(Appendix~\ref{sec:appendix-gate-uniform}) replicates the rejection
against strong uniform defaults, but it postdates the held-out
audit and is a robustness check, not a pre-registered confirmation.
The 284 pristine inventory cases would support a fully
pre-registered replication.

\paragraph{Held-out window discipline.}
The 96-query held-out window was never used to select or tune any
deployed choice or calibration input, but all final measurements (the retrieval
lift, the variant audit, and the fixed-registry run) are reported on
this same window, so they are not mutually independent
confirmations. Per-domain scores remain volatile across windows even
at 16 queries per subject, which is why we make no per-domain
claims; 284 inventory cases remain untouched by any use (including
the budget-sensitivity sweep) for a future, fully separate
confirmation. Some calibration and evaluation queries
also share gold tools (same tool, different arguments), so our
claims concern new queries against a known registry, not unseen
tools.

\paragraph{Selection objective.}
The primary selection score is function-name accuracy with fixed
tie-breakers (Section~\ref{sec:methodology}); alternative objectives
could change chosen configurations on some units
(Appendix~\ref{sec:obj_robust}).

\section*{Ethics Statement}

This work involves automating tool usage by LLM-based agents, which raises several ethical considerations:

\paragraph{Intended Use and Misuse Potential.}
The proposed method is designed to improve the usability of external tools in agent frameworks for legitimate productivity tasks. However, enhanced tool-calling capabilities could potentially be misused to automate harmful activities, such as unauthorized data access or spam generation. Deployers should implement appropriate access controls and monitoring mechanisms.

\paragraph{Transparency and Accountability.}
Automated tool invocation may reduce user visibility into system operations. We recommend that agent frameworks provide clear logging of tool calls and their outcomes to maintain transparency. Users should be informed when tools are being invoked on their behalf.

\paragraph{Data Privacy.}
The tool descriptions and test queries used in our experiments are
derived from publicly available benchmarks (MCPToolBench++,
ToolBench); the \texttt{concise}/\texttt{rich} rewrites were
authored from those descriptions and schemas in an earlier
experimental cycle. All calibration and evaluation inference runs locally with
open-weight models (Ollama-served target LLMs and
\texttt{nomic-embed-text} for retrieval), so no benchmark or deployment
data is sent to external APIs at runtime. In production deployments,
operators should still
audit tool descriptions for sensitive metadata before exposing them
to LLM prompts.

\paragraph{Environmental Considerations.}
The offline calibration phase requires roughly 4 wall-clock hours for
the full 64-scenario calibration on an Apple~M4~Pro (about 4 minutes
per evaluation scenario under our hardware setup). We encourage practitioners
to reuse calibrated configurations across queries served by the same
deployment rather than re-running calibration per query, and to share
calibration outputs (the resulting $(K^*, v^*)$ tables) across
deployments of the same model on similar tool pools.

\FloatBarrier
\bibliography{bibs/tool}

@article{Fan+:2025:MCPToolBench++,
  title   = {{MCPToolBench++}: A Large Scale {AI} Agent Model Context Protocol {MCP} Tool Use Benchmark},
  author  = {Fan, Shiqing and Ding, Xichen and Zhang, Liang and Mo, Linjian},
  journal = {arXiv preprint arXiv:2508.07575},
  year    = {2025},
  url     = {https://arxiv.org/abs/2508.07575}
}

@misc{Anthropic:2024:MCP,
  author       = {{Anthropic}},
  title        = {Model Context Protocol Specification (2024-11-05)},
  year         = {2024},
  howpublished = {\url{https://modelcontextprotocol.io/specification/2024-11-05/index}},
  note         = {Accessed: 2025-01-05}
}

@article{Hsieh+:2023:ToolDoc,
  author     = {Cheng{-}Yu Hsieh and
                Si{-}An Chen and
                Chun{-}Liang Li and
                Yasuhisa Fujii and
                Alexander Ratner and
                Chen{-}Yu Lee and
                Ranjay Krishna and
                Tomas Pfister},
  title      = {Tool Documentation Enables Zero-Shot Tool-Usage with Large Language
                Models},
  journal    = {CoRR},
  volume     = {abs/2308.00675},
  year       = {2023},
  url        = {https://doi.org/10.48550/arXiv.2308.00675},
  doi        = {10.48550/ARXIV.2308.00675},
  eprinttype = {arXiv},
  eprint     = {2308.00675},
  bibsource  = {dblp computer science bibliography, https://dblp.org}
}

@article{Qin+:2024:Survey-ToolLearning,
  title     = {Tool Learning with Foundation Models},
  author    = {Qin, Yujia and Hu, Shengding and Lin, Yankai and Chen, Weize and Ding, Ning and Cui, Ganqu and Zeng, Zheni and Zhou, Xuanhe and Huang, Yufei and Xiao, Chaojun and Han, Chi and Fung, Yi Ren and Su, Yusheng and Wang, Huadong and Qian, Cheng and Tian, Runchu and Zhu, Kunlun and Liang, Shihao and Shen, Xingyu and Xu, Bokai and Zhang, Zhen and Ye, Yining and Li, Bowen and Tang, Ziwei and Yi, Jing and Zhu, Yuzhang and Dai, Zhenning and Yan, Lan and Cong, Xin and Lu, Yaxi and Zhao, Weilin and Huang, Yuxiang and Yan, Junxi and Han, Xu and Sun, Xian and Li, Dahai and Phang, Jason and Yang, Cheng and Wu, Tongshuang and Ji, Heng and Li, Guoliang and Liu, Zhiyuan and Sun, Maosong},
  journal   = {ACM Computing Surveys},
  volume    = {57},
  number    = {4},
  year      = {2024},
  month     = {December},
  publisher = {ACM},
  doi       = {10.1145/3704435},
  url       = {https://doi.org/10.1145/3704435}
}

@inproceedings{Schick+:NeurIPS23:Toolformer,
  author    = {Timo Schick and
               Jane Dwivedi{-}Yu and
               Roberto Dess{\`{\i}} and
               Roberta Raileanu and
               Maria Lomeli and
               Eric Hambro and
               Luke Zettlemoyer and
               Nicola Cancedda and
               Thomas Scialom},
  editor    = {Alice Oh and
               Tristan Naumann and
               Amir Globerson and
               Kate Saenko and
               Moritz Hardt and
               Sergey Levine},
  title     = {Toolformer: Language Models Can Teach Themselves to Use Tools},
  booktitle = {Advances in Neural Information Processing Systems 36: Annual Conference
               on Neural Information Processing Systems 2023, NeurIPS 2023, New Orleans,
               LA, USA, December 10 - 16, 2023},
  year      = {2023},
  url       = {http://papers.nips.cc/paper\_files/paper/2023/hash/d842425e4bf79ba039352da0f658a906-Abstract-Conference.html},
  bibsource = {dblp computer science bibliography, https://dblp.org}
}

@inproceedings{Shen+:EMNLP24:WeakToolLearners,
  title     = {Small LLMs Are Weak Tool Learners: A Multi-LLM Agent},
  author    = {Shen, Weizhou and Li, Chenliang and Chen, Hongzhan and Yan, Ming and Quan, Xiaojun and Chen, Hehong and Zhang, Ji and Huang, Fei},
  booktitle = {Proceedings of the 2024 Conference on Empirical Methods in Natural Language Processing},
  pages     = {16658--16680},
  year      = {2024},
  month     = {November},
  address   = {Miami, Florida, USA},
  publisher = {Association for Computational Linguistics},
  doi       = {10.18653/v1/2024.emnlp-main.929},
  url       = {https://aclanthology.org/2024.emnlp-main.929/}
}

@inproceedings{Shen+:NeurIPS-23:HuggingGPT,
  author    = {Yongliang Shen and
               Kaitao Song and
               Xu Tan and
               Dongsheng Li and
               Weiming Lu and
               Yueting Zhuang},
  editor    = {Alice Oh and
               Tristan Naumann and
               Amir Globerson and
               Kate Saenko and
               Moritz Hardt and
               Sergey Levine},
  title     = {HuggingGPT: Solving {AI} Tasks with ChatGPT and its Friends in Hugging
               Face},
  booktitle = {Advances in Neural Information Processing Systems 36: Annual Conference
               on Neural Information Processing Systems 2023, NeurIPS 2023, New Orleans,
               LA, USA, December 10 - 16, 2023},
  year      = {2023},
  url       = {http://papers.nips.cc/paper\_files/paper/2023/hash/77c33e6a367922d003ff102ffb92b658-Abstract-Conference.html},
  bibsource = {dblp computer science bibliography, https://dblp.org}
}

@inproceedings{Brown+:NeurIPS-20:FewShotLearners,
  author    = {Brown, Tom and Mann, Benjamin and Ryder, Nick and Subbiah, Melanie and Kaplan, Jared D and Dhariwal, Prafulla and Neelakantan, Arvind and Shyam, Pranav and Sastry, Girish and Askell, Amanda and Agarwal, Sandhini and Herbert-Voss, Ariel and Krueger, Gretchen and Henighan, Tom and Child, Rewon and Ramesh, Aditya and Ziegler, Daniel and Wu, Jeffrey and Winter, Clemens and Hesse, Chris and Chen, Mark and Sigler, Eric and Litwin, Mateusz and Gray, Scott and Chess, Benjamin and Clark, Jack and Berner, Christopher and McCandlish, Sam and Radford, Alec and Sutskever, Ilya and Amodei, Dario},
  booktitle = {Advances in Neural Information Processing Systems},
  editor    = {H. Larochelle and M. Ranzato and R. Hadsell and M.F. Balcan and H. Lin},
  pages     = {1877--1901},
  publisher = {Curran Associates, Inc.},
  title     = {Language Models are Few-Shot Learners},
  url       = {https://proceedings.neurips.cc/paper_files/paper/2020/file/1457c0d6bfcb4967418bfb8ac142f64a-Paper.pdf},
  volume    = {33},
  year      = {2020}
}

@article{Paranjape+:2023:ART,
  title   = {{ART}: Automatic multi-step reasoning and tool-use for large language models},
  author  = {Paranjape, Bhargavi and Lundberg, Scott and Singh, Sameer and Hajishirzi, Hannaneh and Zettlemoyer, Luke and Ribeiro, Marco Tulio},
  journal = {arXiv preprint arXiv:2303.09014},
  year    = {2023},
  url     = {https://arxiv.org/abs/2303.09014}
}

@inproceedings{Cai+:ICLR-24:LLMToolMaker,
  author    = {Cai, Tianle and Wang, Xuezhi and Ma, Tengyu and Chen, Xinyun and Zhou, Denny},
  title     = {Large Language Models as Tool Makers},
  booktitle = {The Twelfth International Conference on Learning Representations,
               {ICLR} 2024, Vienna, Austria, May 7-11, 2024},
  publisher = {OpenReview.net},
  year      = {2024},
  url       = {https://openreview.net/forum?id=qV83K9d5WB},
  bibsource = {dblp computer science bibliography, https://dblp.org}
}

@article{thoppilan2022lamda,
  title   = {{LaMDA}: Language Models for Dialog Applications},
  author  = {Thoppilan, Romal and De Freitas, Daniel and Hall, Jamie and Shazeer, Noam and Kulshreshtha, Apoorv and Cheng, Heng-Tze and Jin, Alicia and Bos, Taylor and Baker, Leslie and Du, Yu and Li, YaGuang and Lee, Hongrae and Zheng, Huaixiu Steven and Ghafouri, Amin and Menegali, Marcelo and Huang, Yanping and Krikun, Maxim and Lepikhin, Dmitry and Qin, James and Chen, Dehao and Xu, Yuanzhong and Chen, Zhifeng and Roberts, Adam and Bosma, Maarten and Zhao, Vincent and Zhou, Yanqi and Chang, Chung-Ching and Krivokon, Igor and Rusch, Will and Pickett, Marc and Srinivasan, Pranesh and Man, Laichee and Meier-Hellstern, Kathleen and Morris, Meredith Ringel and Doshi, Tulsee and Santos, Renelito Delos and Duke, Toju and Soraker, Johnny and Zevenbergen, Ben and Prabhakaran, Vinodkumar and Diaz, Mark and Hutchinson, Ben and Olson, Kristen and Molina, Alejandra and Hoffman-John, Erin and Lee, Josh and Aroyo, Lora and Rajakumar, Ravi and Butryna, Alena and Lamm, Matthew and Kuzmina, Viktoriya and Fenton, Joe and Cohen, Aaron and Bernstein, Rachel and Kurzweil, Ray and Aguera-Arcas, Blaise and Cui, Claire and Croak, Marian and Chi, Ed and Le, Quoc},
  journal = {arXiv preprint arXiv:2201.08239},
  year    = {2022},
  url     = {https://arxiv.org/abs/2201.08239}
}

@inproceedings{yao2023react,
  title     = {ReAct: Synergizing Reasoning and Acting in Language Models},
  author    = {Yao, Shunyu and Zhao, Jeffrey and Yu, Dian and Du, Nan and Shafran, Izhak and Narasimhan, Karthik and Cao, Yuan},
  booktitle = {International Conference on Learning Representations (ICLR)},
  year      = {2023},
  url       = {https://arxiv.org/abs/2210.03629}
}

@inproceedings{Qin+:2024:ToolLLM,
  title     = {{ToolLLM}: Facilitating Large Language Models to Master 16000+ Real-world APIs},
  author    = {Qin, Yujia and Liang, Shihao and Ye, Yining and Zhu, Kunlun and Yan, Lan and Lu, Yaxi and Lin, Yankai and Cong, Xin and Tang, Xiangru and Qian, Bill and Zhao, Sihan and Hong, Lauren and Tian, Runchu and Xie, Ruobing and Zhou, Jie and Gerstein, Mark and Li, Dahai and Liu, Zhiyuan and Sun, Maosong},
  booktitle = {The Twelfth International Conference on Learning Representations (ICLR)},
  year      = {2024},
  note      = {Spotlight},
  url       = {https://arxiv.org/abs/2307.16789}
}

@article{Luo+:2025:MCPUniverse,
  title   = {{MCP-Universe}: Benchmarking Large Language Models with Real-World Model Context Protocol Servers},
  author  = {Luo, Ziyang and Shen, Zhiqi and Yang, Wenzhuo and Zhao, Zirui and Jwalapuram, Prathyusha and Saha, Amrita and Sahoo, Doyen and Savarese, Silvio and Xiong, Caiming and Li, Junnan},
  journal = {arXiv preprint arXiv:2508.14704},
  year    = {2025},
  note    = {Salesforce AI Research},
  url     = {https://arxiv.org/abs/2508.14704}
}

@article{Wang+:2025:MCPBench,
  title         = {{MCP-Bench}: Benchmarking {Tool-Using} {LLM} Agents with Complex {Real-World} Tasks via MCP Servers},
  author        = {Wang, Zhenting and Chang, Qi and Patel, Hemani and Biju, Shashank and Wu, Cheng-En and Liu, Quan and Ding, Aolin and Rezazadeh, Alireza and Shah, Ankit and Bao, Yujia and Siow, Eugene},
  journal       = {arXiv preprint arXiv:2508.20453},
  year          = {2025},
  eprint        = {2508.20453},
  archiveprefix = {arXiv},
  primaryclass  = {cs.CL},
  url           = {https://arxiv.org/abs/2508.20453}
}

@article{Nussbaum+:2024:Nomic,
  title         = {Nomic Embed: Training a Reproducible Long Context Text Embedder},
  author        = {Nussbaum, Zach and Morris, John X. and Duderstadt, Brandon and Mulyar, Andriy},
  journal       = {arXiv preprint arXiv:2402.01613},
  year          = {2024},
  eprint        = {2402.01613},
  archiveprefix = {arXiv},
  primaryclass  = {cs.CL},
  url           = {https://arxiv.org/abs/2402.01613}
}

@inproceedings{Du+:2024:AnyTool,
  title     = {{AnyTool}: Self-Reflective, Hierarchical Agents for Large-Scale {API} Calls},
  author    = {Du, Yu and Wei, Fangyun and Zhang, Hongyang},
  booktitle = {Forty-first International Conference on Machine Learning (ICML)},
  year      = {2024},
  url       = {https://arxiv.org/abs/2402.04253}
}

@inproceedings{Huang+:2024:MetaTool,
  title     = {{MetaTool} Benchmark for Large Language Models: Deciding Whether to Use Tools and Which to Use},
  author    = {Huang, Yue and Shi, Jiawen and Li, Yuan and Fan, Chenrui and Wu, Siyuan and Zhang, Qihui and Liu, Yixin and Zhou, Pan and Wan, Yao and Gong, Neil Zhenqiang and Sun, Lichao},
  booktitle = {International Conference on Learning Representations (ICLR)},
  year      = {2024},
  url       = {https://arxiv.org/abs/2310.03128}
}

@article{Liu+:2024:ToolACE,
  title   = {{ToolACE}: Winning the Points of {LLM} Function Calling},
  author  = {Liu, Weiwen and Huang, Xu and Zeng, Xingshan and Hao, Xinlong and Yu, Shuai and Li, Dexun and Wang, Shuai and Gan, Weinan and Liu, Zhengying and Yu, Yuanqing and others},
  journal = {arXiv preprint arXiv:2409.00920},
  year    = {2024},
  url     = {https://arxiv.org/abs/2409.00920}
}

@article{Robertson+:2009:BM25,
  author  = {Robertson, Stephen and Zaragoza, Hugo},
  title   = {The Probabilistic Relevance Framework: {BM25} and Beyond},
  journal = {Foundations and Trends in Information Retrieval},
  volume  = {3},
  number  = {4},
  pages   = {333--389},
  year    = {2009}
}

@inproceedings{Cormack+:SIGIR09:RRF,
  author    = {Cormack, Gordon V. and Clarke, Charles L. A. and Buettcher, Stefan},
  title     = {Reciprocal Rank Fusion Outperforms {C}ondorcet and Individual Rank Learning Methods},
  booktitle = {Proceedings of the 32nd International ACM SIGIR Conference on Research and Development in Information Retrieval},
  pages     = {758--759},
  year      = {2009}
}

@inproceedings{Khattab+:ICLR24:DSPy,
  title     = {{DSPy}: Compiling Declarative Language Model Calls into Self-Improving Pipelines},
  author    = {Khattab, Omar and Singhvi, Arnav and Maheshwari, Paridhi and Zhang, Zhiyuan and Santhanam, Keshav and Vardhamanan, Sri and Haq, Saiful and Sharma, Ashutosh and Joshi, Thomas T. and Moazam, Hanna and Miller, Heather and Zaharia, Matei and Potts, Christopher},
  booktitle = {The Twelfth International Conference on Learning Representations (ICLR)},
  year      = {2024}
}

@inproceedings{Yuan+:NAACL25:EasyTool,
  title     = {{EasyTool}: Enhancing {LLM}-based Agents with Concise Tool Instruction},
  author    = {Yuan, Siyu and Song, Kaitao and Chen, Jiangjie and Tan, Xu and Shen, Yongliang and Kan, Ren and Li, Dongsheng and Yang, Deqing},
  booktitle = {Proceedings of the 2025 Conference of the Nations of the Americas Chapter of the Association for Computational Linguistics ({NAACL})},
  year      = {2025}
}

@inproceedings{Shi+:ACL25:ToolRet,
  title     = {Retrieval Models Aren't Tool-Savvy: Benchmarking Tool Retrieval for Large Language Models},
  author    = {Shi, Zhengliang and Wang, Yuhan and Yan, Lingyong and Ren, Pengjie and Wang, Shuaiqiang and Yin, Dawei and Ren, Zhaochun},
  booktitle = {Findings of the Association for Computational Linguistics: {ACL} 2025},
  year      = {2025}
}

@inproceedings{Molfetta+:EMNLP25:PORTS,
  title     = {{PORTS}: Preference-Optimized Retrievers for Tool Selection with Large Language Models},
  author    = {Molfetta, Lorenzo and Frisoni, Giacomo and Monaldini, Nicol{\`o} and Moro, Gianluca},
  booktitle = {Proceedings of the 2025 Conference on Empirical Methods in Natural Language Processing ({EMNLP})},
  pages     = {10007--10030},
  year      = {2025}
}

\clearpage
\appendix

\section{Metric definitions}
\label{sec:appendix-metrics}

We grade a generation against the benchmark's gold call with no
semantic relaxation, in three steps.

\paragraph{Parsing.} The raw completion is parsed by a three-stage
fallback: (i)~parse the whole output as JSON; (ii)~if that fails,
extract the JSON inside a Markdown code fence; (iii)~otherwise scan
for the first \emph{balanced} \texttt{\{...\}} block, tracking string
state and escapes so that braces inside string literals do not close
the object (this stage is the ``stack-based bracket repair''
referenced in the code description of
Appendix~\ref{sec:reproducibility}; it is active in all runs). The object must carry a tool name under either
\texttt{tool\_name} or \texttt{name}, and an argument object under
\texttt{arguments}, \texttt{parameters}, or \texttt{args} (an absent
argument key is read as \texttt{\{\}}). Failure at all three stages is
an \texttt{invalid\_call}. These are the only normalisations we apply,
and they are applied identically to every method and model. All runs
use \texttt{format=json\_schema}, so the parser is a safety net rather
than the primary extraction path.

\paragraph{Function-name correctness.} \textsc{FnNameCorrect} holds
iff parsing succeeded and the emitted tool name is
\emph{string-identical} to the gold tool's name (the tool-id suffix
after the source prefix). No alias table, casing fold, or fuzzy match
is used; canonical ids are owned by the dataset side.

\paragraph{Argument correctness and Pass@1.} \textsc{ArgsCorrect}
holds iff \textsc{FnNameCorrect} holds \emph{and} the parsed argument
object is equal to the gold argument object under exact structural
equality: identical key sets and identical values, compared after JSON
decoding. Concretely, we do \emph{not} coerce \texttt{"5"} to $5$, do
\emph{not} allow a schema default to be omitted or restated, do
\emph{not} canonicalise equivalent path spellings, and do \emph{not}
accept a superset of the gold keys. Key order is irrelevant (Python
dict equality), but nothing else is forgiven.
$\text{Pass@1} = \textsc{FnNameCorrect} \wedge \textsc{ArgsCorrect}$.

This is deliberately the strictest reading, chosen so that no grader
heuristic can flatter a method; the cost is that Pass@1 \emph{lower
bounds} semantic correctness, and the argument-bound residual we
report for Pay (Section~\ref{sec:experiments}) mixes genuine argument
errors with formatting differences a permissive grader would accept.
Because the grader is identical across all conditions, this
conservatism affects absolute levels rather than the method contrasts
that carry our claims. A relaxed-grader ablation is left to future
work.

\section{Reproducibility}
\label{sec:reproducibility}

The accompanying code release provides:
\begin{itemize}
    \item \textbf{Code}: Complete pipeline source in
        \texttt{scripts/} and \texttt{src/} (Ollama HTTP client with
        retry / format / think parameters, JSON-Schema-constrained
        parser with stack-based bracket repair, pool builder with
        random / hard\_schema\_nn distractor sampling, retrieval
        evaluator, generation runner, per-scenario calibration solver,
        aggregator, and figure generator).
    \item \textbf{Configs}: All experiment YAMLs in
        \texttt{configs/experiments/} (Smoke, Pilot v1, v1.1, v2,
        Stage~3 main, Stage~3 v2, Stage~3 v3, Stage~3 v4, all-tools),
        each self-contained and re-runnable.
    \item \textbf{Tests}: 40 unit tests covering parser, pool builder,
        retrieval metrics, and selection logic (all passing).
    \item \textbf{Data}: Raw generation logs for every stage.
        Headline (\texttt{v1} regime): $6{,}144$ calibration rows,
        $4 \times 6{,}144$ held-out arms (retrieval-axis lift and
        policy contrasts), $4 \times 3{,}072$ uniform-variant audit
        arms, $2 \times 768$ fixed-registry arms, a $3{,}072$-row
        uniform calibration grid (gate robustness), and $1{,}536$
        Full-Calib plus $2 \times 384$ R-Calib
        (\texttt{concise}/as-is) development-window rows for the
        Full-Pool comparison (references: $1{,}152$ Full-Pool rows). Development cycle
        (dense and excluded-\texttt{generic} regimes):
        $2 \times 16{,}896$ grid rows plus $3{,}072$
        $n_{\text{cal}}{=}24$ ablation rows -- released for the
        record; no headline claim rests on them
        (Appendix~\ref{sec:appendix-ledger}). Every row carries
        \texttt{qexp\_prompt} and \texttt{retrieval\_method}
        fields, so regimes are machine-checkable.
    \item \textbf{Runbook}: A reproduction runbook
        (\texttt{docs/repro\_runbook.md}) walks through environment
        setup, model pulls, pool construction, calibration, evaluation,
        Full-Pool baseline, combined-model aggregation, reparse, and
        sanity thresholds (Apple~M4~Pro~24\,GB wall time
        $\sim$15~h end-to-end for the eight-model dataset).
\end{itemize}

\subsection{Infrastructure}
All experiments run locally via Ollama~0.24 on a MacBook Pro (16-inch,
Apple~M4~Pro, 24\,GB unified memory). Target LLMs use
\texttt{temperature=0}, \texttt{num\_ctx=8192},
\texttt{num\_predict=384}, \texttt{OLLAMA\_NUM\_PARALLEL=1},
\texttt{OLLAMA\_KEEP\_ALIVE=30m}. Embedding model:
\texttt{nomic-embed-text} via Ollama. No external (proprietary) LLM is
invoked at runtime.

\subsection{Model identifiers (Ollama tags, digests, quantizations)}
Table~\ref{tab:model_ids} lists the Ollama tag, the 12-char prefix
of the local manifest SHA-256 (matching the value reported by
\texttt{ollama list}), the reported parameter count, architecture
family, and quantization for every model used. All target LLMs are
\texttt{Q4\_K\_M} GGUF quantizations served by Ollama~0.24; reported
parameter counts are Ollama's own \texttt{parameters} field (which for
Gemma~4 e4B reports total weights $8.0$\,B, of which $\sim$4\,B are
effective via the per-layer activation policy). The embedding model
(\texttt{nomic-embed-text}) shares the same Ollama daemon. The
12-char prefix is sufficient for local manifest identification against
\texttt{ollama list}; the full 64-char manifest SHA-256 digests
required for byte-exact reproduction are released alongside the code
in the runbook (\texttt{docs/repro\_runbook.md}~\S5.1). Upstream
Ollama tags can be refreshed over time, so the manifest digest is
the canonical identifier of the weights used in this paper.

\begin{table}[h]
\centering
\scriptsize
\setlength{\tabcolsep}{3pt}
\begin{tabular}{l|l|r|l|l}
\hline
\textbf{Ollama tag} & \textbf{Digest} & \textbf{Params} & \textbf{Arch.} & \textbf{Quant.} \\
\hline
\texttt{gemma3:4b}        & \texttt{a2af6cc3eb7f} & 4.3B  & gemma3   & Q4\_K\_M \\
\texttt{gemma4:e4b}       & \texttt{c6eb396dbd59} & 8.0B$^\dagger$ & gemma4   & Q4\_K\_M \\
\texttt{qwen3:4b}         & \texttt{359d7dd4bcda} & 4.0B  & qwen3    & Q4\_K\_M \\
\texttt{qwen3:8b}         & \texttt{500a1f067a9f} & 8.2B  & qwen3    & Q4\_K\_M \\
\texttt{qwen3.5:4b}       & \texttt{2a654d98e6fb} & 4.7B  & qwen35   & Q4\_K\_M \\
\texttt{granite4.1:8b}    & \texttt{444af1c4b2fe} & 8.8B  & granite  & Q4\_K\_M \\
\texttt{llama3.1:8b}      & \texttt{46e0c10c039e} & 8.0B  & llama    & Q4\_K\_M \\
\texttt{deepseek-r1:8b}   & \texttt{6995872bfe4c} & 8.2B  & qwen3$^\ddagger$ & Q4\_K\_M \\
\hline
\texttt{nomic-embed-text} & \texttt{0a109f422b47} & --- & bert     & F16 \\
\hline
\end{tabular}
\caption{Exact model identifiers. $^\dagger$Gemma~4 e4B: Ollama's
\texttt{parameters} field reports $8.0$\,B total weights; effective
activation count is $\sim 4$\,B. $^\ddagger$The \texttt{deepseek-r1:8b}
tag served by Ollama at the time of our experiments is reported by
\texttt{ollama show} as architecture \texttt{qwen3}; the
DeepSeek-R1-Distill family includes both Llama- and Qwen-based
distillations and the Ollama default tag has been refreshed across
generations, so readers reproducing our results should pull the exact
digest above rather than relying on the \texttt{:8b} alias.}
\label{tab:model_ids}
\end{table}

\subsection{Data licenses}
MCPToolBench++~\cite{Fan+:2025:MCPToolBench++} is CC BY 4.0.
ToolBench~\cite{Qin+:2024:ToolLLM} is Apache 2.0. Both permit
research reproduction and derivative work with attribution.

\subsection{Code availability}
We provide an anonymous supplementary archive containing the
optimization framework, calibration solver, pool builder, runbook, and
the curated 685-tool extended repository for review; the repository
will be released publicly upon acceptance.

\section{Algorithms and Calibration Cost}
\label{sec:appendix-algo}

\begin{algorithm}[h]
\caption{\textsc{ConfigSelect}: per-unit $(K^*, v^*)$ selection.}
\label{alg:configselect}
\begin{algorithmic}[1]
\Require unit $u = (m, P, d)$; calibration set $D_{\text{cal}}$;
config space $\mathcal{C} = \mathcal{K} \times \mathcal{V}$
\Ensure $(K^*_u, v^*_u)$
\State $\texttt{scores} \gets \emptyset$
\ForAll{$(K, v) \in \mathcal{C}$}
  \ForAll{$q \in D_{\text{cal}}$}
    \State build pool of $P$ tools with distractor type $d$; retrieve top-$K$ for $q$; prompt $m$ with variant $v$
  \EndFor
  \State $\texttt{scores}[(K, v)] \gets \textsc{FnNameAcc}(D_{\text{cal}}; m, P, d, K, v)$
\EndFor
\State \Return $\arg\max_{(K, v)} \texttt{scores}[(K, v)]$, tie-broken by (arg-acc $\uparrow$, invalid-rate $\downarrow$, latency $\downarrow$).
\end{algorithmic}
\end{algorithm}

\begin{algorithm}[h]
\caption{\textsc{CalibHier}: hierarchical backoff selector.}
\label{alg:calibhier}
\begin{algorithmic}[1]
\Require unit $u=(m,P,d)$; model-sharing units $\mathcal{U}_m$;
calibration set $D_{\text{cal}}$; config space $\mathcal{C}$;
threshold $\tau=1/n_{\text{cal}}$
\Ensure deployable config $c_{\text{hier},u}$
\State $c_u \gets \textsc{ConfigSelect}(u, D_{\text{cal}}, \mathcal{C})$
\ForAll{$c \in \mathcal{C}$}
  \State $s_u(c) \gets \textsc{FnNameAcc}(D_{\text{cal}}; u, c)$
  \State $s_m(c) \gets |\mathcal{U}_m|^{-1}
    \sum_{u' \in \mathcal{U}_m} \textsc{FnNameAcc}(D_{\text{cal}}; u', c)$
\EndFor
\State $c_m \gets \arg\max_{c \in \mathcal{C}} s_m(c)$,
using the same tie-breakers as Algorithm~\ref{alg:configselect}
\State $\Delta \gets s_u(c_u) - s_u(c_m)$
\If{$\Delta > \tau$}
  \State \Return $c_u$
\Else
  \State \Return $c_m$
\EndIf
\end{algorithmic}
\end{algorithm}

For $|\mathcal{C}| = 6$ and $|D_{\text{cal}}| = 16$ calibration cases
per scenario (distributed across six subjects), calibration requires
$6 \times 16 = 96$ LLM calls per scenario. Across eight evaluated models
and eight $(P, d)$ pairs this totals $8 \times 8 \times 96 = 6{,}144$
calibration generations, taking roughly 4\,h on a single
Apple~M4~Pro -- about 4 minutes per evaluation scenario on our
hardware. The cost is paid once; runtime cost is one retrieval and
one LLM call per query.

\paragraph{Per-scenario amortization.}
Averaged over $\mathcal{C}$, the mean prompt token count of a
calibration call is $1{,}936$ tokens (heavier $(K{=}10, \texttt{rich})$
configurations dominate the sum). One $96$-call calibration therefore
spends $\sim 1.86 \times 10^{5}$ prompt tokens per scenario. Calib-hier
saves $2{,}783 - 2{,}258 = 525$ tokens/query vs.\ Top-10~(avg) and
$3{,}280 - 2{,}258 = 1{,}022$ tokens/query vs.\ Top-10~(rich). The
break-even query volumes per scenario are therefore
$\sim$$360$ vs.\ the variant-averaged default and $\sim$$180$ vs.\
the rich-only default; deployments below these thresholds spend more
on calibration than they recover at inference. Calibration cost is
itself a one-shot artifact: re-using the variant files and the
existing $96$-call calibration on a new query batch is free.

\section{$K$ Selection Rationale}
\label{sec:appendix-k-rationale}

We restrict the configuration space to $K \in \{3, 10\}$. The choice
is anchored to two operating points of deployed MCP routers:

\begin{itemize}[leftmargin=*,nosep]
\item $K{=}3$ is the smallest retrieval depth that empirically reaches
non-trivial gold-tool recall on the 685-tool pool while keeping the
prompt small ($\sim$1.5--2.5\,k tokens, with rich descriptions). It
probes whether heavy filtering helps a small LLM avoid distractors.
\item $K{=}10$ is the upper end of retrieval depth that fits
within $\texttt{num\_ctx}{=}8192$ when paired with rich descriptions
and our system prompt ($\sim$6--7\,k tokens worst-case). It probes
the recall-vs.-distractor tradeoff at the budget ceiling.
\end{itemize}

Widening $\mathcal{K}$ to $\{1, 3, 5, 10, 20\}$ would multiply the
per-scenario calibration cost from $|\mathcal{C}|\,n_{\text{cal}}{=}96$
to $240$ generations per scenario, scaling $\sim$4\,h end-to-end
calibration to $\sim$10\,h, without changing the structure of the
per-scenario selection optimization. $K{=}20$ at $\texttt{num\_ctx}{=}8192$ also
risks prompt truncation under rich descriptions. A finer $K$-sweep is
a natural extension and is not run in this submission because of the
calibration budget and prompt-length constraints; we report the
chosen endpoints' performance honestly and do not extrapolate to
unsampled $K$.

\section{Description-Variant Construction}
\label{sec:appendix-prompts}

Three description variants per tool are pre-computed once and then
kept fixed for all calibration and evaluation runs:

\begin{enumerate}
    \item \textbf{As-is}: the normalized source description.
    \item \textbf{Concise}: a shorter description that preserves the
        tool's core intent and, for ToolBench distractors, required
        argument cues.
    \item \textbf{Rich}: a more verbose description with usage and
        parameter hints derived from the tool documentation and schema
        metadata.
\end{enumerate}
For MCPToolBench++, we use the static curated variant files distributed
with our experimental artifact (\texttt{\{subject\}\_org},
\texttt{\{subject\}\_concise}, and \texttt{\{subject\}} for rich).
For ToolBench distractors, we construct analogous \texttt{as\_is},
\texttt{concise}, and \texttt{rich} JSONL files with deterministic
templates. The framework treats variants as fixed inputs; they could
instead be supplied by a strong LLM or human curator, but no
case-specific rewriting is performed, and the rewrites were
produced from tool schemas and descriptions only, blind to all
evaluation queries and outcomes. We release the exact variant
files used in the experiments. Table~\ref{tab:desc_variants} shows the
three variants for the \texttt{read\_file} tool.

\begin{table}[h]
\centering
\small
\begin{tabular}{l|p{5.5cm}}
\hline
\textbf{Variant} & \textbf{Description} \\
\hline
As-is & ``Read the complete contents of a file from the file system. Handles various text encodings and provides detailed error messages...'' \\
\hline
Concise & ``Reads the contents of a file. Can be used to read the entire file, or just the first or last N lines.'' \\
\hline
Rich & ``Use this tool to read the contents of a file. You can read the entire file, or just the first few lines (head) or the last few lines (tail). This is the primary tool for inspecting file contents.'' \\
\hline
\end{tabular}
\caption{Description variants for \texttt{read\_file} tool.}
\label{tab:desc_variants}
\end{table}

\section{Per-Variant Static Top-10 Baselines}
\label{sec:appendix-top10-variants}

Table~\ref{tab:top10_variants} breaks the variant-averaged Top-10 (avg)
baseline into its three constituent single-variant baselines, in
the dense-retrieval regime. \texttt{as-is} is uniquely weak ($0.365$
macro, $-0.089$ vs.\ \texttt{rich}); \texttt{concise} ($0.449$) is
identical to Calib-glob (Calib-glob is defined as the global
$(K{=}10, v{=}\texttt{concise})$ winner, Section~\ref{sec:methodology}),
so the Calib-glob column in Table~\ref{tab:multimodel} is exactly the
Top-10~(\texttt{concise}) reading. The Top-10~(avg) row in
Table~\ref{tab:multimodel} therefore sits between \texttt{as-is} and
the better-on-average \texttt{rich}/\texttt{concise} variants; the
$+0.040$ gain of Calib-hier vs.\ Top-10~(avg) on the scalable grid is largely a
choice about \emph{which static variant to default to}, with the
remaining $+0.008$ over the strongest single-variant default
(Top-10~(\texttt{rich})) not statistically distinguishable from zero
under query-level uncertainty (Appendix~\ref{sec:appendix-bootstrap}).

\begin{table}[h]
\centering
\small
\scriptsize
\setlength{\tabcolsep}{3pt}
\begin{tabular}{l|ccc|c|c}
\hline
 & \multicolumn{3}{c|}{\textbf{Top-10 by variant}} & \textbf{Top-10} & \textbf{rich$-$} \\
\textbf{Model} & \textbf{as-is} & \textbf{concise} & \textbf{rich} & \textbf{(avg)} & \textbf{as-is} \\
\hline
Gemma 3 (4B)              & 0.292 & 0.349 & 0.391 & 0.344 & $+.099$ \\
Granite 4.1 (8.8B)        & 0.344 & 0.474 & 0.443 & 0.420 & $+.099$ \\
Gemma 4 e4B               & 0.427 & 0.495 & 0.443 & 0.455 & $+.016$ \\
Qwen 3.5 (4B)             & 0.391 & 0.453 & 0.453 & 0.432 & $+.063$ \\
Qwen 3 (8B)               & 0.385 & 0.479 & 0.469 & 0.444 & $+.083$ \\
Llama 3.1 (8B)            & 0.312 & 0.396 & 0.453 & 0.387 & $+.141$ \\
Qwen 3 (4B)               & 0.401 & 0.495 & 0.490 & 0.462 & $+.089$ \\
DS-R1-Distill (8B)        & 0.365 & 0.453 & 0.490 & 0.436 & $+.125$ \\
\hline
\textbf{Macro mean}       & \textbf{0.365} & \textbf{0.449} & \textbf{0.454} & \textbf{0.422} & \textbf{$+.089$} \\
\textbf{Mean tokens}      & 2638 & 2431 & 3280 & 2783 & \\
\hline
\end{tabular}

\caption{Per-model Pass@1 for the three single-variant
Top-10 baselines, the variant-averaged Top-10~(avg) baseline used
in the main table, and the within-model \texttt{rich}$-$\texttt{as-is}
gap. \texttt{as-is} is uniformly the weakest variant (mean
$-0.089$ vs.\ \texttt{rich}); \texttt{concise}'s macro $0.449$ is
identical to Calib-glob by construction.}
\label{tab:top10_variants}
\end{table}

\paragraph{Variant authoring and length confound.}
\texttt{rich} and \texttt{concise} differ from \texttt{as-is} not
only in style but in artifact source: for MCPToolBench++ tools our
experimental artifact carries three description files
(\texttt{\{subject\}\_org}~$\to$~\texttt{as-is}, the benchmark's
native description;
\texttt{\{subject\}\_concise}~$\to$~\texttt{concise} and
\texttt{\{subject\}}~$\to$~\texttt{rich}, authored in the earlier
experimental cycle), while ToolBench
distractors share the same source description across variants up to
deterministic templating
(Appendix~\ref{sec:appendix-prompts}). Mean description length
quantifies the gap: across the 87 MCPToolBench++ tools, character
counts are $146 \pm 214$ (\texttt{as-is}), $97 \pm 35$
(\texttt{concise}), and $248 \pm 81$ (\texttt{rich}). \texttt{as-is}
has the highest variance because some upstream files are essentially
empty stubs; \texttt{concise} is short and uniform; \texttt{rich} is
the longest. Realised prompt-token cost
(Table~\ref{tab:multimodel}, \texttt{prompt\_eval\_count})
correlates with description length:
$1{,}103/906/1{,}257$ tokens at $K{=}3$ and $2{,}638/2{,}431/3{,}280$
tokens at $K{=}10$ for \texttt{as-is}/\texttt{concise}/\texttt{rich}.
The cross-variant comparison therefore confounds two effects --
description-authoring style \emph{and} per-tool length -- which the
present experiment does not separate. A length-controlled variant
study is a natural extension.

\section{Case Inventory and Window Layout}
\label{sec:appendix-inventory}

Case construction keeps every synthesised query whose gold call names a
tool present in the repository, de-duplicated on
(subject, tool, query text). This yields \textbf{740} candidate cases:
Browser 146, File System 143, Finance 81, Map 144, Pay 156, Search 70.
Windows are cut from one deterministic round-robin ordering over
subjects under seed~42, so any two windows at disjoint offsets are
disjoint by construction:

\begin{center}\small
\begin{tabular}{l|r|r|l}
\hline
\textbf{Window} & \textbf{Offset} & \textbf{$n$} & \textbf{Use} \\
\hline
Calibration & 27 & 16 & both calib.\ stages \\
Development & 43 & 24 & system building; FP refs \\
Held-out    & 67 & 96 & headline measurements \\
Budget-sens. & 163 & 320 & $n_{\text{cal}}$ sweep \\
\hline
\end{tabular}
\end{center}

We note a correction to our own earlier reporting: a previous version of
this work stated that the MCPToolBench++ inventory holds $\approx$87
cases and therefore precludes larger or additional windows. That figure
is the \emph{tool} count, not the case count; the case inventory is 740
and does not bind. After all windows above, 284 cases (the 27 before
the calibration offset and the 257 beyond the budget-sensitivity
region) remain untouched by any use and are available for a future,
fully independent confirmation.

\section{Extended-Pool Construction}
\label{sec:appendix-pool}

The 685-tool extended repository combines two sources:
(i)~MCPToolBench++~\cite{Fan+:2025:MCPToolBench++} contributes 87
tools across six subjects (Browser, File System, Finance, Map, Pay,
Search), used as the gold-tool source; (ii)~ToolBench
~\cite{Qin+:2024:ToolLLM} contributes 600 tools sampled from
$\sim$16{,}000 APIs via round-robin over 50 categories, used
exclusively as distractors. Two within-ToolBench tool-id collisions
are removed after sampling, so the combined repository contains
$87 + 600 - 2 = 685$ tools.

The ToolBench sampling protocol filters APIs per category in
\texttt{data/toolenv/tools/\allowbreak\{Category\}/\allowbreak\{tool\}.json} to those whose
JSON specifications declare at least one callable input parameter and
whose parameters do \emph{not} include credentials (API keys, OAuth
tokens). From the filtered pool we sample round-robin until 600 APIs
are collected, with a fixed random seed (42). Each ToolBench API is
converted to an MCP-compatible JSON schema (name, description,
\texttt{input\_schema}) and emitted in three variants
(\texttt{as\_is}, \texttt{concise}, \texttt{rich}).

For each evaluation case (subject, toolset, query, gold tool), we
construct one pool per (pool size $P$, distractor type $d$) pair as
follows:

\begin{enumerate}
    \item Initialize pool with the gold tool.
    \item If $d = $ \texttt{random}: uniformly sample
        $P{-}1$ distractor tools from the 685-tool repository
        without replacement.
    \item If $d = $ \texttt{hard\_schema\_nn}: rank all non-gold
        tools by cosine similarity to the gold tool's embedded
        schema (using \texttt{nomic-embed-text}); take the top
        $P{-}1$.
    \item Shuffle the pool deterministically (seed = case-hash).
\end{enumerate}

At evaluation time, the query is embedded and
cosine-similarity-ranked against all $P$ tools in the pool, and the
top-$K$ tools are concatenated into the system prompt with the chosen
description variant. The retriever uses Milvus Lite as the vector
backend; all embeddings are cached on disk under
\texttt{cache/embeddings/} keyed by \texttt{sha256(variant+text)} to
avoid recomputation across runs.

\section{Calibration-Size Ablation}
\label{sec:appendix-cal-ablation}

We report the fresh-generation calibration-size ablation in
Table~\ref{tab:cal_ablation}. As a smaller post-hoc sanity check, we
also subset the existing 16-case calibration window into prefixes of
$n_{\text{cal}} \in \{6, 12, 16\}$, re-select $(K^*, v^*)$, and
evaluate on the disjoint eval partition; because these prefixes reuse
the same generated calls rather than adding fresh cases, we use them
only to assess selection instability, not as a headline ablation. The
fresh-generation extension adds 8 new calibration cases per scenario
(indices 19--26 in the global case ordering, disjoint from both the
existing 16-case calibration and the 24-case evaluation), yielding
$n_{\text{cal}}=24$, and re-runs the per-scenario selection procedure.

\begin{table}[h]
\centering
\small
\begin{tabular}{l|cc}
\hline
\textbf{$n_{\text{cal}}$ per scenario} & \textbf{16} & \textbf{24} \\
\hline
Source & full window & full + 8 fresh cases \\
Mean Pass@1 & 0.454 & 0.454 \\
Macro $\Delta$ vs.\ Top-10 & $+$0.032 & $+$0.032 \\
Sign test (W/T/L) & 48/5/11 & 47/6/11 \\
\hline
\end{tabular}
\caption{Calibration-size ablation (fresh generations). The
$n_{\text{cal}}=24$ row adds 8 calibration cases per scenario (indices
19--26 in the global case ordering, disjoint from both the existing
16-case calibration at indices 27--42 and the 24-case evaluation at
indices 43--66). At $n_{\text{cal}}=24$ the macro $\Delta$ is
essentially unchanged ($+0.032 \!\to\! +0.032$); per-model rankings
shift modestly (see Table~\ref{tab:ncal24_per_model}). We interpret
this as evidence that $n_{\text{cal}}=16$ is already near the
diminishing-returns elbow for our setup.}
\label{tab:cal_ablation}
\end{table}

\begin{table}[h]
\centering
\small
\setlength{\tabcolsep}{4pt}
\begin{tabular}{l|rr|r}
\hline
\textbf{Model} & \textbf{$\Delta_{16}$} & \textbf{$\Delta_{24}$} & \textbf{Change} \\
\hline
Gemma 3 (4B)                     & $+$0.099 & $+$0.099 & $\pm$0.000 \\
Llama 3.1 (8B)                   & $+$0.019 & $+$0.019 & $\pm$0.000 \\
Granite 4.1 (8.8B)               & $+$0.038 & $+$0.038 & $\pm$0.000 \\
Qwen 3.5 (4B)                    & $+$0.021 & $+$0.021 & $\pm$0.000 \\
DeepSeek-R1-Distill (8B)         & $+$0.007 & $+$0.017 & $+$0.010 \\
Qwen 3 (8B)                      & $+$0.019 & $+$0.019 & $\pm$0.000 \\
Gemma 4 (e4B)                    & $+$0.035 & $+$0.024 & $-$0.011 \\
Qwen 3 (4B)                      & $+$0.017 & $+$0.017 & $\pm$0.000 \\
\hline
\textbf{Macro mean}              & \textbf{$+$0.032} & \textbf{$+$0.032} & \textbf{$\pm$0.000} \\
\hline
\end{tabular}
\caption{Per-model $\Delta$Pass@1 at $n_{\text{cal}}=16$ vs.\
$n_{\text{cal}}=24$. DeepSeek-R1-Distill-8B's $\Delta$ rises
from $+0.007$ to $+0.017$ at the larger calibration; Gemma~4 e4B
drops by $-0.011$. Other models are essentially unchanged.
Aggregate macro mean is unchanged at $+0.032$, suggesting the
calibration is close to saturation at $n_{\text{cal}}=16$. We do not
test $n_{\text{cal}} > 24$ for compute-budget reasons; the case
inventory permits it (Appendix~\ref{sec:appendix-inventory}).}
\label{tab:ncal24_per_model}
\end{table}

\subsection{Window-position robustness (2nd disjoint calibration window)}
We re-run the full $n_{\text{cal}}{=}16$ calibration on a second
case-index-disjoint window at offset~$11$ (i.e.\ indices~11--26 in
the round-robin global ordering, disjoint from both the main
calibration $[27,43)$ and the eval window $[43,67)$), reusing the
same eval window for measurement. Macro Pass@1 of Calib-hier is
$0.4551$ on W2 vs.\ $0.4622$ on W1 ($\Delta_{\text{macro}}{=}{-}0.0071$,
within the per-scenario calibration noise floor of $\pm 0.03$ reported in
Section~\ref{sec:applicability}); the static-retrieval gain
Calib-hier vs.\ Top-10~(avg) is $+0.033$ on W2 (vs.\ $+0.040$ on
W1) and remains
strictly positive at every pool size ($+0.025$, $+0.023$, $+0.043$,
$+0.038$ for $P{=}32/64/128/256$). The retain structure shifts
($42{+}1$ keeps / $21$ backoffs on W1 $\to$ $34{+}0$ keeps / $30$
backoffs on W2; both at $n_{\text{cal}}{=}16$), and per-scenario Calib-unit selections agree on only
$16/64$ ($25\%$) units across the two windows. Four of eight
per-model winners switch description variant
(\texttt{concise}~$\leftrightarrow$~\texttt{rich}), inflating W2 mean
prompt tokens to $2963$ (vs.\ $2258$ on W1). The macro accuracy
claim is therefore window-robust, but the specific $(K^*, v^*)$
selections -- and the realised prompt cost -- inherit the small
calibration budget's variance. Further disjoint windows are available
(Appendix~\ref{sec:appendix-inventory}); we did not run a third for
compute-budget reasons.

\subsection{Calib-hier at $n_{\text{cal}}{=}24$}
We re-derive Calib-hier on the same fresh-generation $n_{\text{cal}}{=}24$
window (Algorithm~\ref{alg:calibhier} with $\tau{=}1/24{\approx}0.0417$).
The retain pattern is essentially unchanged: \textbf{43 trivial keeps
(unit choice $\equiv$ per-model winner), 1 non-trivial keep, 20
backoffs}. The single non-trivial keep is the \emph{same}
Gemma~3 (pool~32, random) unit as at $n_{\text{cal}}{=}16$, now
with a 2-case lead ($\sim 0.083 > \tau$). The macro Pass@1 is
$0.4622$ -- identical to Calib-hier at $n_{\text{cal}}{=}16$, and to
Calib-model at either calibration size. Mean prompt tokens are
$2258$, also unchanged. Selection agreement with the
$n_{\text{cal}}{=}16$ Calib-unit choices is $58/64$ ($91\%$). We
read this as direct evidence that $n_{\text{cal}}{=}24$ is \emph{not}
large enough to push Calib-hier away from per-model: lead values remain
quantised at coarse $1/n_{\text{cal}}{=}0.042$ increments, which is
still close to the empirical $\pm 0.03$ Pass@1 noise floor of
per-scenario selection (Section~\ref{sec:applicability}). Sweeping
$n_{\text{cal}}$ further is a matter of compute budget rather than data
(Appendix~\ref{sec:appendix-inventory}); we leave it to future work.

\section{Statistical Sensitivity: Case- and Two-Way Bootstrap}
\label{sec:appendix-bootstrap}

Every contrast in the paper is reported under three resampling
schemes. \emph{Scenario-cluster} bootstrap resamples the 64
evaluation scenarios; because every scenario shares the same query
set, it does not reflect query-level sampling variance. We therefore
also report:
\begin{itemize}[topsep=2pt,itemsep=0pt,leftmargin=*]
\item \emph{Case-cluster bootstrap}: resample the evaluation cases
(96 on the held-out window, 24 on the development window) with
replacement, keep the 64 scenarios fixed, and re-evaluate the
macro $\Delta$Pass@1.
\item \emph{Two-way cluster bootstrap}: independently resample both
scenarios and cases each replicate. This is the most conservative
of the three CIs because it accounts for variance contributions on
both axes.
\end{itemize}

Table~\ref{tab:bootstrap_two_way} reports all three intervals
($B{=}4{,}000$ replicates, percentile method) for the
development-cycle dense-regime contrasts. The principal takeaways
are:
(i)~Calib-hier vs Top-10~(avg) ($\Delta{=}{+}0.040$) is strictly
positive under \emph{all three} resampling schemes -- even the most
conservative two-way CI is $[+0.007, +0.076]$ -- so the
granularity-calibration gain over the variant-averaged static
retrieval default is
robust to query-level uncertainty;
(ii)~Calib-hier vs Top-10~(\texttt{rich}) ($\Delta{=}{+}0.008$) is
non-significant under the scenario-cluster CI $[-0.007, +0.024]$
and \emph{strongly swamped} by case-level variance under
case-cluster $[-0.084, +0.104]$ and two-way $[-0.088, +0.104]$;
we therefore do not claim a Pass@1 advantage of Calib-hier over the
strongest evaluated single-variant static baseline;
(iii)~Calib-hier vs Calib-model is identically $0$ on macro and the
two-way CI is within $\pm 0.004$, confirming that at
$n_{\text{cal}}{=}16$ the wrapper carries no Pass@1 information
beyond per-model;
(iv)~Calib-unit vs Top-10~(\texttt{rich}) collapses to
$\Delta{=}{+}0.001$ -- per-scenario selection's macro gain over the best
static variant is essentially zero under query-level uncertainty
even though it wins on four of six subjects
(Appendix~\ref{sec:rich_compare}).

\begin{table}[h]
\centering
\scriptsize
\setlength{\tabcolsep}{1.5pt}
\begin{tabular}{l|r|ccc}
\hline
\textbf{Contrast} & \textbf{$\Delta$} & \textbf{Sce.} & \textbf{Case} & \textbf{2-way} \\
\hline
hier $-$ T10\,(avg)  & $+.040$ & $[+.03,+.05]$ & $[+.01,+.07]$ & $[+.01,+.08]$ \\
hier $-$ T10\,(rich) & $+.008$ & $[-.01,+.02]$ & $[-.08,+.10]$ & $[-.09,+.10]$ \\
hier $-$ T10\,(con.) & $+.013$ & $[+.00,+.03]$ & $[+.00,+.03]$ & $[-.00,+.04]$ \\
hier $-$ C-model     & $\pm.000$ & $[+.00,+.00]$ & $[-.00,+.00]$ & $[-.00,+.00]$ \\
hier $-$ C-glob      & $+.013$ & $[+.00,+.03]$ & $[+.00,+.03]$ & $[-.00,+.03]$ \\
unit $-$ T10\,(avg)  & $+.032$ & $[+.02,+.04]$ & $[+.01,+.06]$ & $[+.01,+.06]$ \\
unit $-$ T10\,(rich) & $+.001$ & $[-.01,+.02]$ & $[-.07,+.08]$ & $[-.08,+.08]$ \\
\hline
\end{tabular}
\caption{Macro-mean $\Delta$Pass@1 with three resampling-based
95\% CIs (percentile, $B{=}4{,}000$); development-window analysis.
\emph{Sce.} clusters the 64 evaluation scenarios; \emph{Case}
clusters the 24 evaluation cases; \emph{Two-way} resamples both.
Calib-hier's gain over the variant-averaged static retrieval
default Top-10~(avg) is strictly positive under all three; its tie
against Top-10~(\texttt{rich}) is heavily swamped by case variance,
so within this development interval Calib-hier's accuracy claim
holds against the static retrieval default only, not against the
strongest single-variant static baseline.}
\label{tab:bootstrap_two_way}
\end{table}

\subsection{Held-out-window contrasts (headline, deployed \texttt{v1})}
\label{sec:appendix-bootstrap-rcalib}
Table~\ref{tab:bootstrap_rcalib} reports the three resampling
schemes ($B{=}5{,}000$; rows paired on (scenario, case)) for every
contrast the main text relies on, all under the deployed
hybrid+qx(\texttt{v1}) configuration. The 96-query held-out window
gives the case axis real resolution: the retrieval-axis lift
excludes zero under \emph{all three} schemes, for both the deployed
R-Calib policy and the Full-Calib ablation, and persists with
query-level significance on the fixed 685-tool registry. The
context-assembly contrast (Full Calib $-$ R-Calib) is bounded
within $[-.011, +.020]$ at query level in both regimes; in the
dense regime the unit and case intervals sit marginally above zero
while the two-way interval includes it (these rows are printed at
three decimals for exactly this reason) -- the basis of RQ1b's
``at most $+0.007$ observed, unsupported under the most
conservative resampling.'' The Full-Pool contrasts live on the 24-query development
window (where the references exist) and are correspondingly wide.

\begin{table}[h]
\centering
\scriptsize
\setlength{\tabcolsep}{1.5pt}
\resizebox{\columnwidth}{!}{%
\begin{tabular}{l|r|ccc}
\hline
\textbf{Contrast} & \textbf{$\Delta$} & \textbf{Sce.} & \textbf{Case} & \textbf{2-way} \\
\hline
\multicolumn{5}{l}{\emph{Retrieval-axis lift (calibrated $-$ dense), held-out 96q, 8 models}} \\
\textbf{R-Calib}    & $+.057$ & $[+.05,+.07]$ & $[+.03,+.09]$ & $[+.03,+.09]$ \\
Full Calib          & $+.056$ & $[+.05,+.06]$ & $[+.02,+.09]$ & $[+.02,+.09]$ \\
\hline
\multicolumn{5}{l}{\emph{Retrieval-axis lift, fixed 685-tool registry, held-out 96q, 4 models}} \\
as-is    & $+.060$ & --- & $[+.01,+.12]$ & $[+.00,+.12]$ \\
concise  & $+.070$ & --- & $[+.02,+.13]$ & $[+.01,+.14]$ \\
\hline
\multicolumn{5}{l}{\emph{Full Calib $-$ R-Calib (context-assembly value), held-out 96q}} \\
under dense       & $+.007$ & $[+.001,+.014]$ & $[+.000,+.014]$ & $[-.001,+.019]$ \\
under calibrated  & $+.006$ & $[-.004,+.016]$ & $[-.011,+.020]$ & $[-.015,+.025]$ \\
\hline
\multicolumn{5}{l}{\emph{vs Full-Pool, development 24q window, 4-model subset}} \\
\textbf{R-Calib} $-$ FP\,(as-is) & $+.008$ & $[-.03,+.06]$ & $[-.09,+.09]$ & $[-.10,+.11]$ \\
R-Calib(as-is) $-$ FP\,(as-is) & $-.023$ & $[-.07,+.03]$ & $[-.13,+.07]$ & $[-.14,+.08]$ \\
R-Calib(as-is) $-$ (\texttt{cn}) & $-.031$ & $[-.05,-.01]$ & $[-.08,+.01]$ & $[-.09,+.03]$ \\
\textbf{R-Calib} $-$ FP\,(cn)    & $-.044$ & $[-.07,-.02]$ & $[-.14,+.04]$ & $[-.15,+.04]$ \\
Full Calib $-$ FP\,(as-is) & $-.003$ & $[-.07,+.07]$ & $[-.12,+.09]$ & $[-.14,+.12]$ \\
Full Calib $-$ FP\,(cn)    & $-.055$ & $[-.10,-.00]$ & $[-.17,+.04]$ & $[-.19,+.06]$ \\
R-Calib $-$ Full Calib     & $+.010$ & $[-.02,+.04]$ & $[-.06,+.08]$ & $[-.07,+.09]$ \\
\hline
\end{tabular}}
\caption{Headline contrasts under three resampling schemes
(percentile, $B{=}5{,}000$), all with the deployed \texttt{v1}
configuration. \textbf{R-Calib} is the deployed policy (calibrated
retriever, fixed default); \textbf{Full Calib} adds CA-Calib
(hier). The retrieval-axis lift excludes zero under every scheme on
the held-out window and on the fixed registry; the Full-Pool
contrasts support ``no detected difference from FP(as-is)'' only.}
\label{tab:bootstrap_rcalib}
\end{table}

\subsection{Development-cycle contrasts (exploratory;
\texttt{generic} regime, 24-query window)}
The corresponding analysis from the development cycle -- run under
the later-excluded \texttt{generic} prompt on the 24-query
development window -- is retained for the record: there, the
retrieval-axis lift for the Full-Calib policy was $+.056$ with case
CI $[-.02,+.14]$ and two-way $[-.03,+.14]$ (both including zero),
which is precisely why the held-out window was created; and the
Full-Calib-vs-FP(concise) contrast was an exact zero with
$\pm.09$-wide two-way intervals. Those runs support no headline
claim.

\paragraph{Interpretation.}
Scenario-only CIs treat the evaluation cases as a fixed inventory
and report the variance of a deployer who must commit to a single
configuration over all of them. Case-cluster and two-way CIs report
the additional variance one would inherit by drawing a fresh query
sample from the same population, and are the right CIs to consult
when a reader asks ``would the conclusion change under a different
query inventory?''. The pattern of which contrasts survive which
resampling scheme is the part of the empirical story we want
readers to weight: granularity-calibration vs.\ the variant-averaged
static retrieval default is robust; Calib-hier vs.\
Top-10~(\texttt{rich}) is not.

\section{Per-Pool, Per-Subject, and Per-Model CI Tables}
\label{sec:appendix-per-pool}

All tables and figures in this section report the
dense-retrieval regime.

\begin{table*}[h]
\centering
\setlength{\tabcolsep}{3pt}
\begin{tabular}{l|cc|cccc|r}
\hline
 & \multicolumn{2}{c|}{\textbf{Static}} & \multicolumn{4}{c|}{\textbf{Calibrated}} & \\
\textbf{Model} & \textbf{Top-10} & \textbf{Top-10} & \textbf{Calib-} & \textbf{Calib-} & \textbf{Calib-} & \textbf{Calib-hier} & \textbf{Upper} \\
 & \textbf{(avg)} & \textbf{(rich)} & \textbf{glob} & \textbf{model} & \textbf{unit} & \textbf{(ours)} & \textbf{Limit} \\
\hline
Gemma 3 (4B)       & 0.344 & 0.391 & 0.349 & \textbf{0.453} & 0.443 & \textbf{0.453} & 0.464 \\
Granite 4.1 (8.8B) & 0.420 & 0.443 & \textbf{0.474} & \textbf{0.474} & 0.458 & \textbf{0.474} & 0.474 \\
Gemma 4 e4B$^\dagger$  & 0.455 & 0.443 & \textbf{0.495} & \textbf{0.495} & 0.490 & \textbf{0.495} & 0.495 \\
Qwen 3.5 (4B)      & 0.432 & \textbf{0.453} & \textbf{0.453} & \textbf{0.453} & \textbf{0.453} & \textbf{0.453} & 0.484 \\
Qwen 3 (8B)        & 0.444 & 0.469 & \textbf{0.479} & \textbf{0.479} & 0.464 & \textbf{0.479} & 0.490 \\
Llama 3.1 (8B)     & 0.387 & \textbf{0.453} & 0.396 & 0.396 & 0.406 & 0.396 & 0.464 \\
Qwen 3 (4B)        & 0.462 & 0.490 & \textbf{0.495} & \textbf{0.495} & 0.479 & \textbf{0.495} & 0.505 \\
DeepSeek-R1-Dist.$^\ddagger$ (8B) & 0.436 & \textbf{0.490} & 0.453 & 0.453 & 0.443 & 0.453 & 0.500 \\
\hline
\textbf{Macro mean} & 0.422 & 0.454 & 0.449 & \textbf{0.462} & 0.454 & \textbf{0.462} & 0.484 \\
\textbf{Mean tokens}$^\S$ & 2783 & 3280 & 2431 & 2222 & \textbf{2138} & 2258 & --- \\
\hline
\end{tabular}

%
%

\caption{\textbf{Full per-model Pass@1 across all eight LLMs and
six methods (development-cycle deployment comparison).}
Per-model Pass@1 over 192 unit-case rows per model for each
single selected configuration (24 cases $\times$ 4 pool sizes
$\times$ 2 distractor strategies); variant-averaged static methods
additionally average over the three description variants. The
bottom row reports mean prompt-only \texttt{prompt\_eval\_count}
and excludes output tokens.
\textbf{Calib-glob}{=}$(10, \texttt{concise})$ globally;
\textbf{Calib-model} per model; \textbf{Calib-unit} per
evaluation scenario; \textbf{Calib-hier} is the hierarchical
wrapper. Bold marks the best deployable value (Pass@1 max /
tokens min); Upper Limit is a post-hoc oracle, excluded from
bolding. Calib-hier matches Calib-unit on $43/64$ scenarios but
$42$ are trivial agreements with Calib-model and only one is a
non-trivial per-scenario retain; the other $21$ scenarios back
off to Calib-model, so the wrapper reduces to per-model on
$63/64$ scenarios overall. It matches Calib-model's $0.462$
macro but uses slightly more prompt tokens ($2258$ vs.\
$2222$); relative to the two static defaults, it cuts prompt
cost by $19$--$31$\% (Appendix~\ref{sec:hier_backoff}).}
\label{tab:multimodel}
\end{table*}

\begin{table*}[h]
\centering
\small
\setlength{\tabcolsep}{4pt}
\begin{tabular}{l|cccc|c}
\hline
\textbf{Method} & \textbf{$P{=}32$} & \textbf{$P{=}64$} & \textbf{$P{=}128$} & \textbf{$P{=}256$} & \textbf{Mean} \\
\hline
Top-3 (avg)                   & 0.424 & 0.396 & 0.378 & 0.332 & 0.383 \\
Top-10 (avg)                  & 0.454 & 0.440 & 0.402 & 0.394 & 0.422 \\
Top-10 (rich)                 & 0.479 & 0.453 & \textbf{0.448} & \textbf{0.435} & 0.454 \\
Calib-unit                    & 0.495 & 0.469 & 0.440 & 0.406 & 0.454 \\
Calib-hier (\emph{ours})      & \textbf{0.500} & \textbf{0.484} & 0.440 & 0.425 & \textbf{0.462} \\
\hline
$\Delta$ Calib-hier vs.\ Top-10 (avg)    & $+$0.046 & $+$0.044 & $+$0.038 & $+$0.030 & $+$0.040 \\
$\Delta$ Calib-hier vs.\ Top-10 (rich)   & $+$0.021 & $+$0.031 & $-$0.008 & $-$0.010 & $+$0.008 \\
\hline
\end{tabular}

%

\caption{Pass@1 by pool size, averaged across models / distractors /
variants. Calib-hier outperforms variant-averaged
Top-10 at every pool size; relative to Top-10~(rich), it wins at
$P{=}32/64$ ($+0.021/+0.031$) and trails slightly at $P{=}128/256$
($-0.008/-0.010$).}
\label{tab:per_pool}
\end{table*}

\begin{table*}[h]
\centering
\begin{tabular}{l|cccccc|c}
\hline
\textbf{Method} & \textbf{Brw} & \textbf{FS} & \textbf{Fin} & \textbf{Map} & \textbf{Pay} & \textbf{Src} & \textbf{Mean} \\
\hline
Fixed Top-3 (avg)             & 0.849 & 0.012 & 0.646 & 0.276 & 0.216 & 0.297 & 0.383 \\
Fixed Top-10 (avg)            & 0.844 & 0.034 & 0.818 & 0.259 & 0.202 & 0.379 & 0.423 \\
Fixed Top-10 (rich)           & 0.863 & \textbf{0.070} & 0.746 & 0.281 & 0.172 & \textbf{0.590} & \textbf{0.454} \\
Calib-unit (per-unit ablation) & \textbf{0.914} & 0.039 & \textbf{0.828} & \textbf{0.309} & \textbf{0.211} & 0.426 & \textbf{0.454} \\
\hline
$\Delta$ Calib-unit vs.\ Top-10 (avg)    & $+$0.070 & $+$0.005 & $+$0.010 & $+$0.049 & $+$0.009 & $+$0.047 & $+$0.032 \\
$\Delta$ Calib-unit vs.\ Top-10 (rich)   & $+$0.051 & $-$0.031 & $+$0.082 & $+$0.028 & $+$0.039 & $-$0.164 & $+$0.000 \\
\hline
\end{tabular}

%
%
%

\caption{Per-subject Pass@1 averaged over eight models, four pool
sizes, two distractor strategies, and (for Fixed methods) three
description variants. Brw=Browser, FS=File System, Fin=Finance,
Src=Search. The Calib-unit row (per-scenario ablation) is shown to
expose per-subject heterogeneity that the coarser methods average
away: per-scenario selection improves all four non-degenerate subjects
(Browser $+0.070$, Map $+0.049$, Search $+0.047$, Pay $+0.009$ vs
Top-10 (avg)); the two degenerate subjects are treated separately
(File System retrieval-bound with 72.7\% gold-not-retrieved;
Finance has low gold-tool diversity). Calib-hier mostly backs off
to per-model at $n_{\text{cal}}{=}16$, so
its per-subject pattern tracks Calib-model rather than Calib-unit.}
\label{tab:pass1}
\end{table*}

\begin{table}[h]
\centering
\small
\resizebox{\columnwidth}{!}{\setlength{\tabcolsep}{4pt}
\begin{tabular}{l|cc|cc}
\hline
\textbf{Method} & \textbf{random} & \textbf{hard\_nn} &
\textbf{$\Delta$ vs T10(avg)} & \textbf{$\Delta$ vs T10(rich)} \\
\hline
Top-3 (avg)              & 0.458 & 0.307 & --- & --- \\
Top-10 (avg)             & 0.497 & 0.349 & --- & --- \\
Top-10 (rich)            & 0.508 & 0.400 & --- & --- \\
Calib-unit               & 0.527 & 0.382 & $+.030$/$+.033$ & $+.019$/$-.018$ \\
Calib-hier (\emph{ours}) & \textbf{0.533} & 0.392 & $+.036$/$+.043$ & $+.025$/$-.008$ \\
\hline
\end{tabular}
}
\caption{Pass@1 by distractor regime, averaged over eight models,
four pool sizes, and (for static methods) three description
variants. $\Delta$ columns give the Calib gain under
\texttt{random}\,/\,\texttt{hard\_schema\_nn} respectively. The
Calib-hier gain over the variant-averaged Top-10 default holds
under \emph{both} regimes ($+0.036$ random, $+0.043$ hard); the
statistical tie with Top-10~(\texttt{rich}) is mildly
regime-dependent ($+0.025$ vs.\ $-0.008$).}
\label{tab:per_distractor}
\end{table}

\begin{table*}[h]
\centering
\small
\begin{tabular}{l|rr|r|c}
\hline
\textbf{Model} & \textbf{Baseline} & \textbf{Calib-unit} & \textbf{$\Delta$ vs.\ Top-10 (avg)} & \textbf{95\% Bootstrap CI} \\
 & \textbf{(Top-10 avg)} &  &  &  \\
\hline
Gemma 3 (4B)                          & 0.344 & \textbf{0.443} & $+$0.099 & $[+0.047, +0.153]$\,$^*$ \\
Granite 4.1 (8.8B)                    & 0.420 & \textbf{0.458} & $+$0.038 & $[+0.010, +0.066]$\,$^*$ \\
Gemma 4 (e4B)                         & 0.455 & \textbf{0.490} & $+$0.035 & $[+0.010, +0.059]$\,$^*$ \\
Qwen 3.5 (4B)                         & 0.432 & \textbf{0.453} & $+$0.021 & $[-0.010, +0.052]$ \\
Qwen 3 (8B)                           & 0.444 & \textbf{0.464} & $+$0.019 & $[-0.009, +0.047]$ \\
Llama 3.1 (8B)                        & 0.387 & \textbf{0.406} & $+$0.019 & $[-0.010, +0.049]$ \\
Qwen 3 (4B)                           & 0.462 & \textbf{0.479} & $+$0.017 & $[-0.009, +0.045]$ \\
DeepSeek-R1-Distill (8B)             & 0.436 & \textbf{0.443} & $+$0.007 & $[-0.024, +0.038]$ \\
\hline
\textbf{Mean (across models)}         & 0.422 & \textbf{0.454} & \textbf{$+$0.032} & $[+0.022, +0.043]$\,$^*$ \\
\hline
\end{tabular}


\caption{Per-model $\Delta$Pass@1 with 95\% paired bootstrap CIs
(cluster bootstrap over the 8 (pool, distractor) units within each
model). Rows sorted by fixed Top-10 baseline. Three of eight models
(Gemma 3, Granite 4.1, Gemma 4 e4B) have CIs strictly excluding zero
(marked $^*$); the other five have positive means but wider CIs that
include zero at $n{=}8$ units per model. The macro-mean across eight
models is $+0.032$ with CI $[+0.022, +0.043]$ (cluster bootstrap over
64 scenarios).}
\label{tab:per_model_ci}
\end{table*}

\begin{figure}[h]
\centering
\includegraphics[width=\columnwidth]{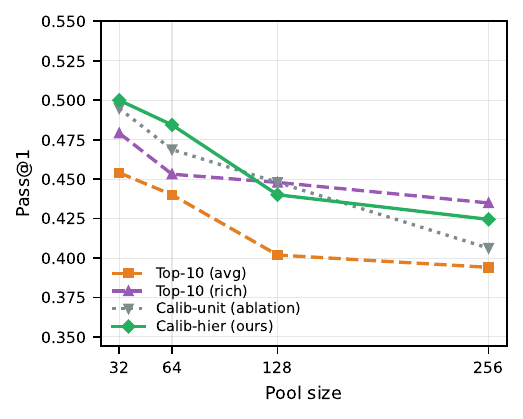}
\caption{Pass@1 vs.\ pool size, averaged over eight models and two
distractor strategies. Top-10 (avg) also averages over three
description variants. \mbox{Calib-unit} is the per-scenario ablation;
\mbox{Calib-hier} is the \mbox{hierarchical} selector.
\mbox{Calib-hier} exceeds Top-10 (avg) at every pool size; Top-10
(rich) remains close at larger pools. All methods decline as $P$
grows.}
\label{fig:pass1_pool}
\end{figure}

\section{Pilot-Setting Reference Tables}
\label{sec:legacy_results}

For context on how the granularity finding shifts with the
experimental setting,
Table~\ref{tab:multimodel_detail_legacy} reports an earlier
pilot configuration of this study ($n{=}6$ mixed weak/strong
baselines, max-32 tool pool, per-domain configuration selection). The
current main results are in Table~\ref{tab:multimodel} and the rest of
Section~\ref{sec:experiments}.

\begin{table*}[t]
\centering
\small
\begin{tabular}{l|l|cccccc|c}
\hline
\textbf{Model} & \textbf{Method} & \textbf{Brw} & \textbf{FS} & \textbf{Fin} & \textbf{Map} & \textbf{Pay} & \textbf{Src} & \textbf{Avg} \\
\hline
\multirow{3}{*}{Gemma 3 (4B)} & Baseline & 0.00 & 0.00 & 0.00 & 0.00 & 0.00 & 0.00 & 0.00 \\
 & Pilot & 0.20 & 0.57 & 0.23 & 0.00 & 0.02 & 0.00 & 0.17 \\
 & Upper Limit & 0.66 & 0.72 & 0.24 & 0.00 & 0.20 & 0.00 & 0.30 \\
\hline
\multirow{3}{*}{Granite 3.3 (8B)} & Baseline & 0.00 & 0.22 & 0.12 & 0.00 & 0.00 & 0.00 & 0.06 \\
 & Pilot & 0.50 & 0.54 & 0.16 & 0.06 & 0.22 & 0.00 & 0.25 \\
 & Upper Limit & 0.76 & 0.76 & 0.26 & 0.10 & 0.34 & 0.04 & 0.38 \\
\hline
\multirow{3}{*}{Granite 4.0 (3B)} & Baseline & 0.00 & 0.74 & 0.32 & 0.00 & 0.00 & 0.06 & 0.19 \\
 & Pilot & 0.15 & 0.74 & 0.26 & 0.00 & 0.18 & 0.07 & 0.23 \\
 & Upper Limit & 0.74 & 0.80 & 0.34 & 0.10 & 0.42 & 0.20 & 0.43 \\
\hline
\multirow{3}{*}{Phi 4 (14B)} & Baseline & 0.62 & 0.78 & 0.10 & 0.20 & 0.44 & 0.02 & 0.36 \\
 & Pilot & 0.52 & 0.67 & 0.06 & 0.12 & 0.34 & 0.06 & 0.30 \\
 & Upper Limit & 0.76 & 0.78 & 0.12 & 0.30 & 0.46 & 0.10 & 0.42 \\
\hline
\multirow{3}{*}{Qwen 3 (8B)} & Baseline & 0.70 & 0.80 & 0.40 & 0.14 & 0.50 & 0.16 & 0.45 \\
 & Pilot & 0.73 & 0.80 & 0.33 & 0.30 & 0.41 & 0.13 & 0.45 \\
 & Upper Limit & 0.80 & 0.80 & 0.40 & 0.34 & 0.50 & 0.20 & 0.51 \\
\hline
\multirow{3}{*}{Qwen 3 think (8B)} & Baseline & 0.78 & 0.78 & 0.44 & 0.20 & 0.50 & 0.18 & 0.48 \\
 & Pilot & 0.75 & 0.78 & 0.34 & 0.14 & 0.46 & 0.13 & 0.43 \\
 & Upper Limit & 0.86 & 0.80 & 0.46 & 0.26 & 0.68 & 0.22 & 0.55 \\
\hline
\end{tabular}
\caption{[Pilot-setting reference.] Per-domain Pass@1 for an earlier
six-model, max-32-pool study; ``Pilot'' denotes that earlier
configuration-selection method, not the current Calib-hier proposal.
Current results are in Table~\ref{tab:multimodel}.}
\label{tab:multimodel_detail_legacy}
\end{table*}

\paragraph{Re-mapping the pilot claim.}
The pilot setting concluded that the optimization benefit had an
\emph{inverse} relationship with baseline strength (Spearman
$\rho = -0.77$, $n = 6$), based on a lineup that included weak
baselines (Granite~3.3, Granite~4.0) and strong baselines (Phi~4,
Qwen~3 think). The main results restrict to eight strong small
open-weight models that practitioners actually deploy; the
``negative gain'' region of the pilot curve is not exercised
(all eight models show positive $\Delta$, with the smallest gain $+0.007$
on DeepSeek-R1-Distill-8B). See Section~\ref{sec:why_inverted}
for the synthesis.

\section{Full-Pool Baseline (Cost--Accuracy Comparison)}
\label{sec:appendix-alltools}

The Full-Pool baseline concatenates every tool in the candidate pool
into the prompt (no retrieval), exercising the LLM's full-context
selection ability. To fit even 64 tools into a single prompt we extend
the context budget to \texttt{num\_ctx=16384} (vs.\ \texttt{8192} for
retrieval-based methods); pools $\geq 128$ exceed this extended budget
on every evaluated model and are therefore not run.

\subsection{Coverage}
Full-Pool is evaluated on a partial-coverage subset: four target models
(\texttt{gemma3\_4b}, \texttt{gemma4\_e4b}, \texttt{qwen3\_4b},
\texttt{qwen3.5\_4b}) $\times$ two pool sizes ($P{\in}\{32, 64\}$)
$\times$ two distractor types $\times$ three description variants
$\times$ 24 evaluation cases per cell $=$ 1{,}152 generations
(reported separately from the 16{,}896 main-protocol logs). The two
omitted pool sizes ($P{\in}\{128, 256\}$) exceed the
\texttt{num\_ctx=16384} budget on every model; the four omitted models
(Qwen~3 8B, Granite~4.1, Llama~3.1, DeepSeek-R1-Distill) are excluded
for compute-budget reasons: Full-Pool latency at $P{=}64$ scales with
model size and at the 8B class exceeds 60\,s per call on our hardware,
against an already-paid 4\,h main calibration budget reported in
Section~\ref{sec:methodology}. We retain
this coverage subset rather than postpone the Full-Pool comparison
entirely because it still admits an apples-to-apples comparison on the
four-model, two-pool intersection. Cost and accuracy comparisons
below restrict the fixed Top-10~(rich) and Calib-hier methods to the
same four-model, two-pool subset.

\begin{table}[t]
\centering
\small
\setlength{\tabcolsep}{3pt}
\resizebox{\columnwidth}{!}{%
\begin{tabular}{l|r|r|r|r}
\hline
\textbf{Method} & \textbf{Pass@1} & \textbf{Pass@1} & \textbf{Prompt} & \textbf{Lat.} \\
(variant)       & \textbf{all 6}  & \textbf{excl.\ FS} & \textbf{tok.}   & \textbf{(s)} \\
\hline
Full-Pool (\texttt{as-is})   & 0.505 & 0.494 & 10{,}812 & 26.2 \\
Full-Pool (\texttt{concise}) & 0.557 & 0.556 & 9{,}530  & 22.2 \\
Full-Pool (\texttt{rich})    & 0.471 & 0.469 & 12{,}712 & 32.7 \\
Top-10 (\texttt{rich}), dense & 0.456 & 0.531 & 3{,}388  & 6.4  \\
Calib-hier, dense            & 0.503 & \textbf{0.591} & 2{,}273 & 4.7 \\
\hline
\textbf{R-Calib} (deployed \texttt{v1}) & 0.513 & 0.556 & 2{,}981 & 6.7 \\
Full Calib (\texttt{v1}) & 0.503 & 0.584 & \textbf{2{,}011} & \textbf{5.1} \\
{\color{gray}excluded \texttt{generic}} & {\color{gray}0.557} & {\color{gray}0.578} & {\color{gray}2{,}883} & {\color{gray}6.2} \\
\hline
\end{tabular}}
\caption{Full-Pool cost--accuracy on the evaluated four-model
subset (development window, $P{\in}\{32, 64\}$, 2 distractor
types). The \textbf{R-Calib} and Full Calib rows use the deployed
hybrid+qx(\texttt{v1}) retrieval and match main
Table~\ref{tab:fullpool_compact}; the greyed row is the
development-cycle run under the excluded \texttt{generic} prompt,
retained for the record (its higher score inherits the
evaluation-informed prompt design and supports no claim). Under
dense retrieval, Calib-hier is at parity with
Full-Pool(\texttt{as-is}) at $\sim$5$\times$ lower prompt tokens
but trails Full-Pool(\texttt{concise}) by $-0.054$ -- the
diagnostic that motivated retrieval-configuration calibration
(Appendix~\ref{sec:appendix-retrieval-calib}). Retrieval methods
remain applicable at $P{\geq}128$ where every Full-Pool variant
overflows context.}
\label{tab:alltools_pareto}
\end{table}

\subsection{Pool-size sensitivity of Full-Pool (development
window)}
Full-Pool degrades sharply when the pool doubles even within its
context-feasible range: mean Pass@1 drops from $0.557$ at $P{=}32$ to
$0.465$ at $P{=}64$ ($-0.092$). This degradation is consistent with
the literature on long-context selection accuracy and motivates why
even at $P{=}32/64$ a retrieval-then-select pipeline
(Calib-hier $0.503$ on the same subset) competes with the Full-Pool
ceiling at substantially lower per-call cost.

\subsection{Variant choice within Full-Pool}
Among the three variants, \texttt{concise} is the best on average
($0.557$), \texttt{as-is} second ($0.505$), and \texttt{rich} third
($0.471$). This ranking inverts the per-call cost ordering (rich is
longest), reflecting that at full-pool prompts the marginal cost of
verbose descriptions outweighs their per-tool clarity benefit -- a
finding orthogonal to the per-scenario selection result but
consistent with our broader claim that description-variant choice is
context-dependent.

\section{Retrieval-Configuration Calibration}
\label{sec:appendix-retrieval-calib}

The File System analysis (Appendix~\ref{sec:fs_anomaly}) attributes
the dominant failure mode to upstream retrieval misses that no
presentation configuration can recover. The retrieval configuration
is, however, itself calibratable offline -- and, unlike the
$(K, v)$ presentation axes, it can be selected \emph{without any
target-LLM generations}, using gold-tool recall on the calibration
window. This section describes the retrieval-side calibration and
its selection protocol.

\subsection{Candidate retrieval configurations}
We consider three retrieval mechanisms over the same tool pools:
\begin{itemize}[leftmargin=*,nosep]
\item \textbf{dense}: cosine ranking of the query embedding against
  per-tool embeddings (\texttt{nomic-embed-text}); the setting used
  in the main experiments.
\item \textbf{bm25}: BM25~\cite{Robertson+:2009:BM25} ($k_1{=}1.5$,
  $b{=}0.75$) over tokenized tool text, with a tokenizer that splits
  \texttt{snake\_case} and \texttt{camelCase} identifiers so that
  \texttt{read\_text\_file} matches ``read file''.
\item \textbf{hybrid}: reciprocal-rank fusion~\cite{Cormack+:SIGIR09:RRF}
  ($k{=}60$) of the dense and BM25 rankings.
\end{itemize}
Each mechanism can additionally be paired with \textbf{query
expansion}: a small local LLM (Gemma~3~4B, \texttt{temperature=0})
rewrites the query once into operation-aware search keywords, and
the expanded query replaces the raw query on both the dense and
lexical sides. Expansions are computed once per unique query and
cached (first-call latency $0.5$--$1.1$\,s; zero thereafter), so the
runtime remains fully local and training-free. We compare three
expansion prompts: \texttt{v1} (keyword expansion only),
\texttt{generic} (first infer and state the underlying operation as
a verb phrase, even when the request only names objects such as
filenames or coordinates; no domain examples), and \texttt{repo}
(like \texttt{generic}, with an operation-category list derived
mechanically from the registered tool repository's subject names).

\subsection{Selection protocol and result}
Admissibility is decided first: any candidate whose \emph{design}
was informed by evaluation-side observations is excluded before
scoring. This disqualifies \texttt{generic} and \texttt{repo}, whose
operation-inference wording was written after inspecting
evaluation-window retrieval failures in a pilot diagnostic
(Appendix~\ref{sec:appendix-generic-provenance}); \texttt{v1}
predates all failure analysis. Admissible candidates are scored on
the \emph{calibration window only} (the same 16 cases at offset 27
used for $(K, v)$ selection) by gold recall averaged over the two
deployed retrieval depths, $(\text{R@3} + \text{R@10})/2$,
macro-averaged over subjects and description variants.
Table~\ref{tab:retrieval_calib} reports all candidates with the
ineligible ones greyed out for transparency. The admissible winner
-- and the \textbf{deployed headline configuration for every Stage-5
through Stage-7 run} -- is \textbf{hybrid + qx(\texttt{v1})} at
$0.921$ (every \texttt{stage5}--\texttt{stage7} experiment YAML
sets \texttt{retrieval.qexp.prompt:\,v1}, and every generation row
records \texttt{qexp\_prompt}, so configs and logs are
self-identifying). Dense
retrieval is the weakest candidate at every depth. Had
\texttt{generic} been admissible it would have scored $0.923$, a
one-retrieval-case margin over \texttt{v1}; its out-of-sample
behaviour is analysed in
Appendix~\ref{sec:appendix-generic-provenance}.

\begin{table}[t]
\centering
\small
\setlength{\tabcolsep}{4pt}
\resizebox{\columnwidth}{!}{%
\begin{tabular}{l|ccc|c}
\hline
\textbf{Candidate} & \textbf{R@10} & \textbf{R@3} & \textbf{R@1} &
\textbf{$\frac{\text{R@3}+\text{R@10}}{2}$} \\
\hline
dense                       & 0.894 & 0.780 & 0.642 & 0.837 \\
bm25                        & 0.899 & 0.810 & 0.676 & 0.855 \\
hybrid                      & 0.933 & 0.861 & 0.734 & 0.897 \\
\textbf{hybrid+qx (\texttt{v1})} & \textbf{0.958} & \textbf{0.884} & \textbf{0.752} & \textbf{0.921} \\
\hline
\multicolumn{5}{l}{\emph{ineligible (evaluation-informed):}} \\
{\color{gray}dense+qx (\texttt{generic})} & {\color{gray}0.954} & {\color{gray}0.870} & {\color{gray}0.736} & {\color{gray}0.912} \\
{\color{gray}hybrid+qx (\texttt{repo})}   & {\color{gray}0.942} & {\color{gray}0.852} & {\color{gray}0.722} & {\color{gray}0.897} \\
{\color{gray}hybrid+qx (\texttt{generic})}& {\color{gray}0.954} & {\color{gray}0.891} & {\color{gray}0.764} & {\color{gray}0.923} \\
\hline
\end{tabular}}
\caption{Retrieval-candidate selection on the \emph{calibration
window} (16 cases; macro over six subjects, mean over three
description variants and eight pool conditions). Selection metric:
mean gold recall over the deployed depths $K{\in}\{3,10\}$.
Greyed candidates are excluded \emph{a priori} on provenance;
bold marks the deployed configuration.}
\label{tab:retrieval_calib}
\end{table}

\subsection{Retrieval-side transfer of the deployed configuration}
Retrieval recall is deterministic given a configuration and involves
no generations, so we report the deployed hybrid+qx(\texttt{v1})
configuration's transfer directly. Macro gold R@10 across the three
variants: development window $0.786 \to 0.880$ (dense $\to$
deployed), held-out window $0.804 \to 0.905$, fixed 685-tool
registry (as-is) $0.635 \to 0.708$. The lift is present on every
window and grows exactly where distractor load is largest.

\subsection{The excluded \texttt{generic} prompt: provenance and
out-of-sample behaviour}
\label{sec:appendix-generic-provenance}
The \texttt{generic} prompt's operation-inference wording was
written after inspecting evaluation-window retrieval failures in a
pilot diagnostic; it is therefore evaluation-informed by design and
inadmissible under our candidate-hygiene rule, even though its
wording carries no benchmark-specific examples and its selection
score on the calibration window ($0.923$) is a near-tie with
\texttt{v1} ($0.921$). Its out-of-sample behaviour illustrates why
the rule matters: on the development window that informed it,
\texttt{generic} beats \texttt{v1} by $+0.038$ macro R@10, but on
the held-out window that edge halves to $+0.017$ --
roughly half of its apparent advantage was fit to the very window
that inspired it. All results in the main paper use \texttt{v1};
earlier development-cycle generations that used \texttt{generic}
are retained in the released logs (rows are self-identifying via
the \texttt{qexp\_prompt} field) but support no headline claim.

\subsection{Development-cycle generation-level analyses
(exploratory; \texttt{generic} regime)}
\label{sec:rcalib-generations}
The analyses in this subsection predate the final protocol: they
re-ran the development grid ($16{,}896$ generations) under the
later-excluded \texttt{generic} expansion prompt on the 24-query
development window. They motivated design decisions and are
retained for the development record only -- no headline claim rests
on them; the held-out \texttt{v1} results in the main text
supersede them. This run yields the calibrated-retrieval columns of
Table~\ref{tab:granularity_compact} and the Calib-hier columns of
Tables~\ref{tab:per_subject}--\ref{tab:per_model_fullpool}. Three
mechanisms behind the development-window numbers:

\paragraph{(a) $K{=}3$ over-selection.}
Under calibrated retrieval, per-scenario $(K, v)$ selection picks $K{=}3$ on
$51/64$ units (vs.\ a $(10, \texttt{concise})$-dominated selection
under dense retrieval). The calibration window's gold recall is
saturated after retrieval calibration (R@3 is high there), so calibration
fn-name accuracy shows no penalty for shallow retrieval; the
evaluation window, whose queries are harder for the retriever,
does (eval R@3 $0.47$ on File System vs.\ R@10 $0.81$,
\texttt{concise}). This is the mechanism behind the
development-cycle inversion:
fixed Top-10(\texttt{concise}) at $0.542$ macro beats the best
calibrated policy ($0.518$).

\paragraph{(b) File System per-case decomposition.}
Across all 8 models and both distractor regimes (64 rows per
case), the four File System evaluation cases under Calib-hier
score Pass@1 $0.39$/$0.42$/$0.41$/$0.17$. The first three track
their retrieval rates (gold-in-context $0.39$--$0.42$ at the
predominantly-$K{=}3$ selections); the fourth is retrieved almost
always (gold-in-context $0.98$) yet fails on tool selection and
arguments -- a residual failure that no retrieval or presentation
policy addresses. Calib-hier lifts File System from $0.031$ to $0.348$ on
the full grid and from $0.062$ to $0.453$ on the evaluated
four-model subset, still short of Full-Pool's $0.562$. The
depth-$10$ static exploits the repaired recall further -- $0.551$
full-grid, $0.672$ on the subset, exceeding Full-Pool -- which is
why the File System repair reads as a retrieval-side result whose
Pass@1 payoff depends on the depth the selector happens to pick.

\paragraph{(c) Browser regression.}
Browser drops from $0.984$ under dense retrieval to $0.859$ under
Calib-hier (Table~\ref{tab:per_subject}), and sits $-0.094$ below
FP(concise), despite perfect gold recall in both regimes -- so this
is a retrieval-axis \emph{cost}, not a presentation artefact. RRF re-ranking
changes \emph{which} distractors accompany the gold tool in the
prompt: lexical fusion promotes near-duplicate
\texttt{playwright\_*} siblings that dense ranking placed lower,
increasing selection confusions. This is the price of lexical fusion
on subjects with many same-family tools, and together with Pay
($-0.047$) it is the main negative entry in the per-subject ledger.

\begin{figure}[h]
\centering
\includegraphics[width=\columnwidth]{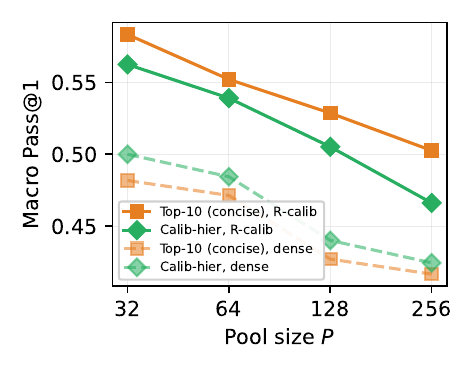}
\caption{Macro Pass@1 vs.\ pool size for fixed
Top-10(\texttt{concise}) and Calib-hier under dense (dashed) vs.\
calibrated (solid) retrieval. Retrieval-axis calibration lifts both
methods at every pool size; within the calibrated-retrieval regime the fixed
concise static tops the calibrated policy at every pool size -- the
development-cycle inversion is not an artifact of pool-size
averaging.}
\label{fig:two_regimes}
\end{figure}

\paragraph{Runtime cost of query expansion.}
Expansion adds one Gemma-3-4B call per \emph{unique} query (mean
$0.81$\,s on our hardware), cached thereafter; per-query amortized
cost in the evaluation runs is negligible, and prompt-token costs
in Table~\ref{tab:granularity_compact} are unaffected because the
expansion is used only for retrieval, never inserted into the
target-LLM prompt.

\subsection{Development-window reference tables}
\label{sec:appendix-devwin-tables}

The following tables are measured on the 24-query development window
under the development-time retrieval regime (hybrid over the
evaluation-informed \texttt{generic} expansion prompt, which the
final protocol excludes a priori; Section~\ref{sec:methodology}).
They are reference material for the development trajectory, not
headline claims.

\begin{table}[h]
\centering\scriptsize
\resizebox{\columnwidth}{!}{\setlength{\tabcolsep}{3.5pt}
\begin{tabular}{l|c|rr|c|l}
\hline
\textbf{Subject} & \textbf{R@10 d$\to$h} & \textbf{FP(as-is)} & \textbf{FP(concise)} & \textbf{Calib-hier d$\to$h} & \textbf{Diagnosis} \\
\hline
Browser     & 1.00\,$\to$\,1.00 & 0.828 & \textbf{0.953} & 0.984\,$\to$\,0.859 & presentation-bound; calib.\ retrieval regresses \\
File System & 0.31\,$\to$\,0.94 & \textbf{0.562} & \textbf{0.562} & 0.062\,$\to$\,0.453 & retrieval repaired, still short of FP \\
Finance     & 1.00\,$\to$\,1.00 & 0.844 & 0.938 & 0.953\,$\to$\,\textbf{0.969} & clean \\
Map         & 0.81\,$\to$\,0.94 & 0.250 & 0.281 & 0.312\,$\to$\,\textbf{0.328} & mixed \\
Pay         & 1.00\,$\to$\,1.00 & \textbf{0.203} & 0.188 & 0.250\,$\to$\,\textbf{0.203} & argument-bound (98\% arg.\ errors) \\
Search      & 0.94\,$\to$\,1.00 & 0.344 & 0.422 & 0.453\,$\to$\,\textbf{0.531} & mixed \\
\hline
\textbf{Macro (all 6)} & 0.84\,$\to$\,0.98 & 0.505 & \textbf{0.557} & 0.503\,$\to$\,\textbf{0.557} & no detectable difference \\
\hline
\end{tabular}
}
\caption{Per-subject Pass@1, development window, evaluated
four-model subset. Calib-hier d$\to$h: under dense vs.\
calibrated retrieval.}
\label{tab:per_subject}
\end{table}

\begin{table}[h]
\centering\scriptsize
\setlength{\tabcolsep}{3pt}
\begin{tabular}{l|rrr|r|l}
\hline
\textbf{Model} & \textbf{FP-as} & \textbf{FP-cn} & \textbf{Calib-hier} & \textbf{$\Delta$ cn} & \textbf{Regime} \\
\hline
Gemma 3 (4B)    & 0.292 & 0.365 & \textbf{0.510} & $\boldsymbol{+0.146}$ & FP-brittle \\
Gemma 4 e4B     & 0.552 & \textbf{0.635} & 0.594 & $-0.042$ & FP-robust \\
Qwen 3 (4B)     & 0.594 & \textbf{0.646} & 0.583 & $-0.062$ & FP-robust \\
Qwen 3.5 (4B)   & \textbf{0.583} & \textbf{0.583} & 0.542 & $-0.042$ & FP-robust \\
\hline
\textbf{Mean}   & 0.505 & \textbf{0.557} & \textbf{0.557} & $\pm0.000$ & --- \\
\hline
\end{tabular}

\caption{Per-model Full-Pool comparison, development window
(development-cycle record; the superseding comparison is main
Table~\ref{tab:fullpool_compact}).}
\label{tab:per_model_fullpool}
\end{table}

\begin{table}[h]
\centering\scriptsize
\setlength{\tabcolsep}{3pt}
\begin{tabular}{l|rr|rr}
\hline
& \multicolumn{2}{c|}{\textbf{dense retrieval}} &
  \multicolumn{2}{c}{\textbf{+ calib.\ retrieval}} \\
\textbf{Policy} & \textbf{Pass@1} & \textbf{Tok.} & \textbf{Pass@1} & \textbf{Tok.} \\
\hline
Top-10 (as-is)     & 0.365 & 2{,}638 & 0.484 & 3{,}039 \\
Top-10 (concise)   & 0.449 & 2{,}431 & \textbf{0.542} & 2{,}775 \\
Top-10 (rich)      & 0.454 & 3{,}280 & 0.501 & 3{,}854 \\
\hline
Calib-glob         & 0.449 & 2{,}431 & 0.483 & \textbf{1{,}422} \\
Calib-model        & \textbf{0.462} & 2{,}222 & 0.515 & 2{,}623 \\
Calib-unit         & 0.454 & \textbf{2{,}138} & 0.505 & 1{,}838 \\
Calib-hier (\textbf{Full Calib}) & \textbf{0.462} & 2{,}258 & 0.518 & 2{,}607 \\
\hline
\end{tabular}

\caption{Calibration policies vs.\ statics on the full grid,
development window, dense vs.\ calibrated retrieval.}
\label{tab:granularity_compact}
\end{table}

\section{Uniform Variant Re-authoring Audit}
\label{sec:appendix-variant-audit}

Auditing the released variant files revealed \emph{asymmetric
authoring}: the 87 gold tools' \texttt{concise}/\texttt{rich}
descriptions are genuine LLM rewrites, while the 600 ToolBench
distractors' were produced by mechanical templating that passes
source garbage through (78/600 \texttt{concise} descriptions under
40 characters, some empty). Any resulting gold-vs-distractor
discriminability is confounded with the variant effect. We therefore
regenerated both variants (\texttt{concise\_u}, \texttt{rich\_u})
for \emph{all} 685 tools with one frozen prompt per variant and one
local model (Gemma~3~4B, \texttt{temperature=0}; single-shot, no
candidate pool, no selection step; word caps 25/80 enforced with
zero \texttt{concise\_u} violations), and evaluated four arms on the
held-out window (four 4B models, hybrid+v1 retrieval, Top-10; 3{,}072
rows each).

The four arms and the headline decomposition are in the main paper
(Table~\ref{tab:variant_audit}): the original \texttt{concise}'s
$+0.044$ over as-is (case CI $[+.017,+.073]$) decomposes into
$+0.012$ that survives uniform authoring (case CI $[-.020,+.040]$)
and $+0.032$ attributable to the asymmetry; holding the retrieval
index at as-is isolates a pure presentation effect of $+0.009$
(retrieval-side share $+0.003$), and under uniform authoring the
ordering stabilizes (\texttt{rich\_u} $>$ \texttt{concise\_u},
$+0.016$).

The residual gap between the original \texttt{concise} and
\texttt{rich\_u} ($+0.017$ macro) confounds the authoring asymmetry
with authoring-model quality (the original gold rewrites used a
proprietary LLM) and is disclosed as a bound rather than resolved:
its case-cluster interval already includes zero at $n{=}96$.
Self-preference check: the authoring model's own generation gain is
the smallest of the four models tested (\texttt{concise\_u}
$+0.005$, \texttt{rich\_u} $\pm0.000$). Uniform re-authoring also
normalizes originally multilingual descriptions to English, which
interacts with the benchmark's Chinese queries and is listed in
Limitations.

\section{Retrieval-Axis Selection: Calibration-Budget Sensitivity}
\label{sec:appendix-ncal-sens}

Because retrieval-axis selection needs no generations, its sensitivity to
the calibration budget is measurable exhaustively. We re-run the
exact selection protocol -- statistic $(\text{R@3}+\text{R@10})/2$,
macro over subjects and variants, all 8 pool conditions; candidates
minus the a-priori-excluded evaluation-informed prompt -- on five
disjoint 64-case windows drawn from inventory untouched by any other
use (offsets $\geq$163), at nested budgets
$n \in \{8, 16, 24, 32, 48, 64\}$.

\begin{table}[h]
\centering
\scriptsize
\setlength{\tabcolsep}{4pt}
\begin{tabular}{r|c|r}
\hline
\textbf{$n$} & \textbf{deployed config wins} & \textbf{mean margin} \\
\hline
 8 & 5/5 & $+0.048$ \\
16 & 3/5 & $+0.030$ \\
24 & 4/5 & $+0.036$ \\
32 & 4/5 & $+0.036$ \\
48 & 4/5 & $+0.042$ \\
64 & 5/5 & $+0.041$ \\
\hline
\end{tabular}
\caption{Retrieval-axis selection stability over five disjoint windows.
The deployed configuration (hybrid + expanded query) is selected in
25/30 cells. All five exceptions pick another expansion- or
lexical-fusion candidate by at most $0.020$ recall (worst:
$-0.020$); \emph{plain dense retrieval never wins a cell}. The
paper's $n_{\text{cal}}{=}16$ is the noisiest budget, but its
selection errors are confined to near-tied calibrated alternatives,
not to the dense default the method replaces.}
\label{tab:ncal_sens}
\end{table}

\section{Held-Out Window: Policy and Failure Detail}
\label{sec:appendix-heldout-tables}

The held-out policy table and the R-Calib failure decomposition are
in the main paper (Tables~\ref{tab:heldout_policies} and
\ref{tab:heldout_failures}). Table~\ref{tab:heldout_failures_fullcalib}
repeats the failure decomposition for the Full-Calib ablation: the
pattern is identical -- retrieval calibration halves upstream misses
while argument errors, unchanged, dominate.

\begin{table}[h]
\centering
\scriptsize
\setlength{\tabcolsep}{4pt}
\begin{tabular}{l|rrrr|r}
\hline
\textbf{Regime} & \textbf{retr.} & \textbf{sel.} & \textbf{arg.} &
\textbf{fmt.} & \textbf{pass} \\
\hline
dense      & .187 & .062 & .293 & .000 & .458 \\
calibrated & .092 & .091 & .304 & .001 & .513 \\
\hline
\end{tabular}
\caption{Held-out failure decomposition (share of all rows,
Full Calib, 8 models); compare main
Table~\ref{tab:heldout_failures} (R-Calib).}
\label{tab:heldout_failures_fullcalib}
\end{table}

\section{Calibration-Gate Detail}
\label{sec:appendix-gate}

The gate (main paper, Eq.~\ref{eq:gate}) scores each axis's
calibrated choice against its fixed default on the calibration
window only. For the context-assembly axes, whose calibrator selects
on that same window, the advantage is estimated by
leave-one-case-out cross-validation: for each of the 16 calibration
cases, the $(K, v)$ selection (at the stated granularity, with the
deployed objective and tie-breakers) is re-run on the remaining 15
cases and the selected configuration is scored against the default
$(10, \texttt{concise})$ on the excluded case, over all 64
scenarios. The retrieval axis is gated the same way (nested): the
candidate selection -- statistic avg(R@3, R@10), macro over
subjects, variants, and all eight pool conditions, the deployed
protocol -- is re-run on each fold's 15 cases and the selected
candidate's recall advantage over dense is scored on the excluded
case; a row-level pairing of gold recall per (scenario, case, $K$,
$v$) from the calibration generations is reported for comparison.
Table~\ref{tab:gate_detail} reports all three
cluster-bootstrap CIs ($B{=}5{,}000$); the main-paper verdicts
(Table~\ref{tab:gate}) use the query-level (case) lower bounds.

\paragraph{Rule vs.\ robustness check.} The gate rule is the LCB
criterion of Eq.~\ref{eq:gate} alone: adopt iff the lower endpoint
of the two-sided 95\% case-cluster percentile bootstrap interval
(i.e.\ the 2.5th percentile of $B{=}5{,}000$ resampled means)
exceeds $\tau{=}0$. The Holm correction reported alongside
Table~\ref{tab:gate} is a \emph{multiplicity robustness check}
over the five gate comparisons (one retrieval, four $(K,v)$
granularities), not part of the rule. Its $p$-values are two-sided
bootstrap probabilities from the same case-cluster resamples,
$p = 2\min(\Pr[\bar{\delta}^{*}\!\leq 0],
\Pr[\bar{\delta}^{*}\!\geq 0])$: the retrieval comparison's
$p < 10^{-3}$ clears the smallest Holm threshold
$\alpha/5 = .01$, and no $(K,v)$ comparison has a positive LCB to
begin with.

\begin{table}[h]
\centering
\scriptsize
\setlength{\tabcolsep}{1.5pt}
\begin{tabular}{l|r|ccc}
\hline
\textbf{Contrast} & \textbf{$\hat{\Delta}$} & \textbf{Unit} & \textbf{Case} & \textbf{2-way} \\
\hline
$R$ (nested LOO)     & $+.087$ & ---             & $[+.025,+.178]$ & --- \\
$R$ (in-window pair) & $+.087$ & $[+.080,+.094]$ & $[+.025,+.177]$ & $[+.024,+.176]$ \\
$(K,v)$ glob         & $-.014$ & $[-.045,+.017]$ & $[-.080,+.041]$ & $[-.090,+.057]$ \\
$(K,v)$ model        & $+.022$ & $[-.007,+.052]$ & $[-.029,+.068]$ & $[-.036,+.083]$ \\
$(K,v)$ unit         & $+.029$ & $[+.002,+.059]$ & $[-.010,+.070]$ & $[-.019,+.086]$ \\
$(K,v)$ hier         & $+.021$ & $[-.008,+.051]$ & $[-.028,+.066]$ & $[-.036,+.082]$ \\
\hline
\end{tabular}
\caption{Gate estimates on the v1 calibration window (nested
leave-one-case-out for the $R$ and $(K,v)$ rows; the in-window
pairing row is a consistency check). Only the retrieval axis clears
zero at query level; Calib-unit's positive unit-level bound
illustrates exactly the granularity/query-level gap the gate is
designed to respect.}
\label{tab:gate_detail}
\end{table}

\subsection{Uniform-corpus re-run (robustness check)}
\label{sec:appendix-gate-uniform}

The main gate is scored against the development-selected default
$(10, \texttt{concise})$, whose strength partly reflects the
original corpus's authoring asymmetry
(Appendix~\ref{sec:appendix-variant-audit}). To test whether the
context-assembly rejection depends on that default, we re-ran the
calibration-window grid under the uniformly re-authored corpus
($K \in \{3, 10\} \times
\{\texttt{as-is}, \texttt{concise\_u}, \texttt{rich\_u}\}$;
the four 4B models; $3{,}072$ generations; hybrid+qx \texttt{v1})
and re-applied the LOO gate against three defaults
(main Table~\ref{tab:gate_uniform}; Calib-hier keeps the per-unit
choice in 17/512 (unit, fold) decisions there): the held-out-audit-strongest
uniform static $(10, \texttt{rich\_u})$, the
calibration-window-best $K{=}10$ uniform static
$(10, \texttt{concise\_u})$ -- the strong default a deployer could
pick from calibration data alone -- and the zero-intervention
$(10, \texttt{as-is})$. Against both strong defaults, every
granularity again fails at query level. Against the weak as-is
default, every granularity \emph{clears} the gate: the gate is not
a constant ``no'' -- it detects the real headroom a badly authored
default leaves, and rejects only when the default is already
strong. This run postdates the held-out audit (which identified
\texttt{rich\_u} as the strongest uniform static) and is therefore
a robustness check, not a pre-registered confirmation; the
$(10, \texttt{concise\_u})$ column is free of that caveat, since
its default is identified within the calibration grid itself.

Three notes. (i)~Calib-hier's LOO folds keep the per-unit choice
in only 128 of 1{,}024 (unit, fold) decisions -- backing off to the
per-model winner elsewhere (the deployed full-window selection
backs off on 62/64 units) -- so its estimate tracks Calib-model's.
(ii)~The retrieval-axis selection is nested: re-run on each fold's
15 cases it returns hybrid+qx in \emph{all 16 folds}, so the
out-of-fold estimate is free of winner's curse and coincides with
the in-window pairing; its bootstrap $p$ is $<10^{-3}$
($0/5{,}000$ resamples at or below zero), so among the five
gate comparisons (one retrieval, four granularities) the single
rejection survives a Holm correction at $\alpha{=}.05$ (the
smallest $p$ must fall below $.01$). Out-of-window validity is
further supported by the budget-sensitivity sweep (25/30 disjoint
cells; Appendix~\ref{sec:appendix-ncal-sens}) and confirmed on
held-out. (iii)~A secondary check on the
development-cycle grid (24-query window, quarantined
\texttt{generic} regime; Appendix~\ref{sec:rcalib-generations})
agrees with the rejection: every context-assembly granularity's
point estimate against the default is \emph{negative} there (glob
$-.059$, model $-.027$, unit $-.037$, hier $-.023$) with
query-level LCBs at or below $-0.089$. The held-out window then
confirms both verdicts at the Pass@1 level
(Tables~\ref{tab:stage1_lift} and \ref{tab:heldout_policies}).

\section{Protocol Ledger}
\label{sec:appendix-ledger}

Every headline claim mapped to its exact protocol. All rows use the
deployed hybrid+qx(\texttt{v1}) retriever unless marked dense; every
released generation row carries \texttt{qexp\_prompt},
\texttt{retrieval\_method}, and (where applicable)
\texttt{retrieval\_index\_variant} fields, so logs are
self-identifying.

\begin{table}[h]
\centering
\scriptsize
\setlength{\tabcolsep}{2pt}
\resizebox{\columnwidth}{!}{%
\begin{tabular}{l|l|r|l|l}
\hline
\textbf{Claim / table} & \textbf{Window} & \textbf{Q} & \textbf{Models} & \textbf{Rows} \\
\hline
Retrieval-axis lift (Tab.~\ref{tab:stage1_lift}) & held-out & 96 & 8 & $4 \times 6{,}144$ \\
$(K,v)$ value (Tab.~\ref{tab:heldout_policies}) & held-out & 96 & 8 & same runs \\
Variant audit (Tab.~\ref{tab:variant_audit}) & held-out & 96 & 4 (4B) & $4 \times 3{,}072$ \\
Fixed registry (Tab.~\ref{tab:fixed_registry}) & held-out & 96 & 4 (4B) & $2 \times 768$ \\
vs Full-Pool (Tab.~\ref{tab:fullpool_compact}) & devel. & 24 & 4 (4B) & $1{,}536$ + $2{\times}384$ + FP $1{,}152$ \\
$n_{\text{cal}}$ sweep (Tab.~\ref{tab:ncal_sens}) & offsets $\geq$163 & 320 & --- & retrieval-only \\
Calibration ($(K,v)$ + hier) & calib. & 16 & 8 & $6{,}144$ \\
Gate verdicts (Tab.~\ref{tab:gate}) & calib. & 16 & 8 & LOO + retr.-only \\
Uniform gate (Tab.~\ref{tab:gate_uniform}) & calib. & 16 & 4 (4B) & $3{,}072$ (LOO) \\
\hline
\end{tabular}}
\caption{Protocol ledger. ``Rows'' are generation rows in the
released logs; development-cycle grids under the excluded
\texttt{generic} prompt ($2 \times 16{,}896$ rows) are also released
but support no claim in this table.}
\label{tab:protocol_ledger}
\end{table}

\paragraph{Gate formalization timing.} The selective-calibration
framing and the gate of Eq.~\ref{eq:gate} were formalized after the
development cycle. Two facts keep this honest: the gate's inputs
are restricted to the calibration window (its $(K,v)$ rows are
leave-one-case-out re-analyses of the calibration generations, not
new selections), and both deployment candidates it arbitrates
between -- the fixed default $(10, \texttt{concise})$ and the
CA-Calib (hier) pipeline -- were fixed, and measured on the
held-out window, \emph{before} the gate was formulated. The gate
therefore re-derives, from pre-held-out evidence alone, the
deployment recommendation; it did not choose which arms were run.

\section{Fixed-Registry Evaluation}
\label{sec:appendix-fixed-registry}

The main protocol stress-tests retrieval with per-case pools (gold
injected, distractors sampled around it). The most natural MCP
deployment is simpler and harder: one fixed registry serving every
query. We evaluate the 96 held-out queries against the entire
685-tool repository with no per-case pool construction (four 4B
models, fixed Top-10).

\begin{table}[h]
\centering
\scriptsize
\setlength{\tabcolsep}{3pt}
\begin{tabular}{l|rr|rr|c}
\hline
& \multicolumn{2}{c|}{\textbf{dense}} &
  \multicolumn{2}{c|}{\textbf{calibrated}} & \\
\textbf{Variant} & \textbf{P@1} & \textbf{R@10} & \textbf{P@1} &
\textbf{R@10} & \textbf{$\Delta$P@1} \\
\hline
as-is   & 0.279 & 0.635 & 0.339 & 0.708 & $+0.060$ \\
concise & 0.359 & 0.656 & 0.430 & 0.875 & $+0.070$ \\
\hline
\end{tabular}
\caption{Fixed 685-tool registry, held-out window. The retrieval-axis
lift persists in the natural deployment shape and is
query-level significant for both variants (as-is: case CI
$[+.010,+.115]$, two-way $[+.003,+.120]$; concise: case
$[+.016,+.130]$, two-way $[+.005,+.141]$). Absolute levels drop
relative to the 256-tool per-case pools (concise, calibrated:
$0.430$ vs.\ $0.474$) -- the full registry is the harder condition
-- while the lift itself grows, consistent with retrieval quality
mattering more as distractor load rises.}
\label{tab:fixed_registry}
\end{table}

\paragraph{Source-cue normalization ablation.}
Because dense and lexical retrievers exploit surface features
differently, the source-mixing cues (the `\texttt{\_\_}' name
prefix, the per-source category line in the embedding text, and the
provenance prefix in distractor descriptions) could interact with
the dense-vs-calibrated contrast. Stripping all three from every
tool text and re-ranking the same fixed-registry queries
(generation-free) answers this directly: dense R@10 falls from
$0.635$ to $0.573$ while the calibrated retriever is essentially
unchanged ($0.708 \to 0.719$), so the retrieval-side lift
\emph{widens} from $+0.073$ to $+0.146$. The cues were helping the
dense baseline -- chiefly the semantic category line -- not the
calibrated retriever; the headline retrieval-axis contrast is conservative
with respect to this confound.

\section{Extended Analysis}
\label{sec:discussion}

\emph{Development-cycle record.} This appendix analyzes the
\emph{dense-retrieval, 24-query development window} -- the setting
in which the system was built and in which the File System deficit
motivated retrieval-configuration calibration. Its analyses predate
the final protocol, and where they conflict with the held-out
\texttt{v1} results in the main text (notably on the value of
$(K, v)$ calibration, which the development regime overstates), the
main text supersedes them. They are retained as the development
record and for the mechanism analyses that motivated design
decisions.

\subsection{Failure mode taxonomy}
\label{sec:failure_taxonomy}
The Diagnosis column in Table~\ref{tab:per_subject} is grounded in
a four-category decomposition of every row (case $\times$
configuration) in the dense-regime 16{,}896-row evaluation log. A row is
labeled \textbf{retrieval-bound} if the gold tool is not in the
retrieved Top-$K$ (no presentation policy can recover it);
\textbf{argument-bound} if the parsed call has the correct
function name but wrong arguments (failure is in argument
generation, not selection); \textbf{presentation-limited} if the
gold tool is in Top-$K$ but the parsed function name is wrong
(the case calibration could in principle fix); and \textbf{ok}
otherwise. Aggregating per subject (for Calib-hier across all
8 models, 4 pools, 2 distractors) gives: Browser 92\% ok / 7\%
arg / 1\% pres (clean); File System 3\% ok / \textbf{72\%
retrieval-bound} / 23\% arg / 2\% pres; Finance 91\% ok / 9\%
retrieval / 0\% other (clean, edge retrieval); Map 30\% ok / 27\%
retrieval / 23\% arg / 21\% pres (mixed); Pay 22\% ok / 0\%
retrieval / \textbf{78\% arg} / 0\% pres (argument-bound);
Search 39\% ok / 17\% retrieval / 22\% arg / 22\% pres
(mixed, presentation-leaning). File System is retrieval-bound
under the dense embedding setup, so no presentation policy can
recover its missing gold tools (retrieval-configuration
calibration does; Appendix~\ref{sec:appendix-retrieval-calib}).
Pay, by contrast, shows modest gains over Full-Pool(as-is) in both
regimes, but its remaining errors are overwhelmingly
argument-bound -- further Pay gains therefore require better
argument generation rather than tool-context calibration alone.

\subsection{Trend with Baseline Strength}
\label{sec:applicability}
Sorted by fixed\_top10 baseline (ascending), the eight per-model
$\Delta$Pass@1 values are: Gemma~3 ($0.344 \!\to\! +0.099$), Llama~3.1
($0.387 \!\to\! +0.019$), Granite~4.1 ($0.420 \!\to\! +0.038$),
Qwen~3.5 ($0.432 \!\to\! +0.021$), DeepSeek-R1-Distill
($0.436 \!\to\! +0.007$), Qwen~3~8B ($0.444 \!\to\! +0.019$),
Gemma~4 e4B ($0.455 \!\to\! +0.035$), Qwen~3~4B
($0.462 \!\to\! +0.017$). The Spearman rank correlation between
baseline and $\Delta$ is $\rho=-0.48$ ($n=8$, 95\% CI
$[-0.87, +0.36]$): the trend is weakly negative but \emph{not
statistically distinguishable from zero} at this sample size.\footnote{Our released script reports the
\texttt{scipy.stats.spearmanr} value on the stored full-precision
per-model aggregates ($\rho=-0.48$; the per-model values shown in
Table~\ref{tab:multimodel} are rounded to three decimals for display
only). Two of the eight per-model $\Delta$ values (Llama~3.1 and
Qwen~3~8B, both $+0.0191$ before rounding) are tied within the
three-decimal display, so exact or rounded midrank tie handling on
the displayed values yields $\rho \approx -0.53$. Both treatments
give the same qualitative conclusion -- a weak negative trend not
distinguishable from zero at $n{=}8$.} All
eight $\Delta$ values are non-negative, with the smallest gain at the
strongest baseline (DeepSeek-R1-Distill, $+0.007$, with a wide
per-model CI $[-0.024, +0.038]$ that includes zero).

A weaker but defensible reading of the trend is
calibration-noise-aware: with our $n_{\text{cal}}\!=\!16$-case
calibration, the per-scenario selection function has an empirical
standard error of roughly $\pm 0.03$ Pass@1, so when the per-scenario
$K^*\!=\!10$ vs.\ $K^*\!=\!3$ gap is smaller than this, calibration
is essentially a coin flip and the expected $\Delta$ collapses to
within $\pm 0.03$. The aggregate drift toward zero at high baseline
is consistent with this floor.

Calibration-size sensitivity is consistent with the same reading.
Extending the window to $n_{\text{cal}}=24$ with fresh-generation
cases at indices 19--26
(Appendix~\ref{sec:appendix-cal-ablation},
Tables~\ref{tab:cal_ablation} and~\ref{tab:ncal24_per_model})
leaves the macro $\Delta$ essentially unchanged ($+0.032$ at both
budgets); per-model rankings shift modestly, with
DeepSeek-R1-Distill's $\Delta$ rising from $+0.007$ to $+0.017$ and
a few others (Gemma~4 e4B, Qwen~3.5~4B) dropping by $\sim 0.01$.
This suggests $n_{\text{cal}}=16$ is already near the
diminishing-returns elbow; whether a fundamentally larger
$n_{\text{cal}}$ (e.g., 96+) would close the remaining gap to the
per-scenario upper limit (Table~\ref{tab:multimodel}) is a question we
did not answer for compute-budget reasons. The 740-case inventory
(Appendix~\ref{sec:appendix-inventory}) does support such a sweep.

Beyond the development-cycle Full-Pool comparison (per-subject
detail: Table~\ref{tab:per_subject}; the superseding main-paper
comparison is Table~\ref{tab:fullpool_compact},
Section~\ref{sec:experiments}), the secondary scalable full-grid
setting -- where Full-Pool is
unavailable -- shows directionally similar but weaker gains. On the
8-model, $P{\in}\{32,64,128,256\}$ grid, Calib-hier (the
hierarchical backoff policy of Section~\ref{sec:methodology})
delivers a $+0.040$ mean Pass@1 gain over the variant-averaged
static retrieval default Top-10 (95\% cluster bootstrap CI
$[+0.030, +0.050]$; sign test \textbf{54W/3T/7L}, $p\!<\!10^{-4}$).
The per-scenario ablation Calib-unit delivers $+0.032$
($[+0.022, +0.043]$, 48W/5T/11L); all eight per-model Calib-unit
point estimates are positive ($+0.007$ to $+0.099$), though only
three per-model CIs exclude zero
(Table~\ref{tab:per_model_ci}). The Calib-unit baseline trend
(Spearman $\rho{=}{-}0.48$, $n{=}8$) is weakly negative but not
statistically distinguishable from zero.

\begin{figure*}[t]
\centering
\includegraphics[width=\textwidth]{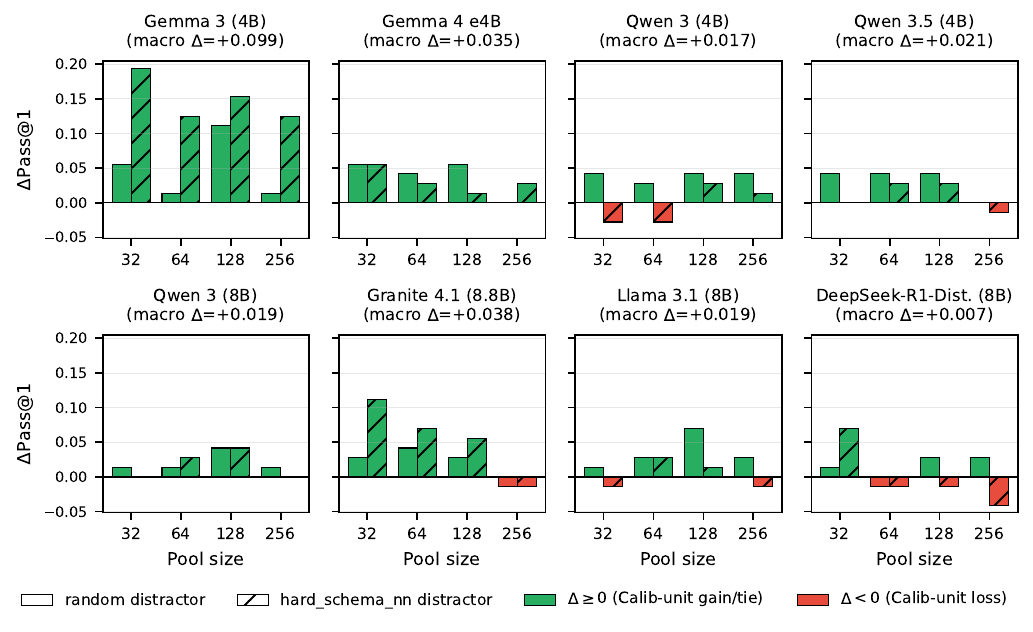}
\caption{$\Delta$Pass@1 of \emph{per-scenario calibration}
(Calib-unit, the per-scenario ablation -- not the final Calib-hier
selector) minus the
variant-averaged fixed Top-10 default, shown as 8 small multiples
(one per model); each tile groups 4 pool sizes $\times$ 2 distractor
strategies (random: solid bar; \texttt{hard\_schema\_nn}: hatched
bar). Subtitle reports per-model macro $\Delta$. The comparator is
the \emph{variant-averaged static retrieval default} Top-10 (avg),
not the strongest single-variant static baseline Top-10 (rich). Aggregate win/tie/loss vs Top-10 (avg): 48/5/11. The
cross-model correlation between fixed Top-10 (avg) baseline
performance and $\Delta$Pass@1 (Spearman $\rho{=}{-}0.48$, $n{=}8$,
95\% CI $[-0.87, +0.36]$) is not statistically distinguishable from
zero.}
\label{fig:delta}
\end{figure*}

\subsection{Development-Cycle Comparison Against the Best
Single-Variant Static Baseline}
\label{sec:rich_compare}
The static-retrieval comparison uses variant-averaged Top-10
(the variant-agnostic static retrieval default). A stronger
single-variant static baseline is fixed Top-10 with the
best-on-average variant -- \texttt{rich} --
which reaches macro-mean Pass@1 of $0.454$, equal to Calib-unit and
$-0.008$ below Calib-hier. Calib-unit wins on four of
the six subjects against Top-10~(rich) (Browser $+0.051$, Finance
$+0.082$, Map $+0.028$, Pay $+0.039$) and loses on Search ($-0.164$,
a domain where rich descriptions are exceptionally informative) and
File System ($-0.031$, near the retrieval-miss floor for all methods);
see Table~\ref{tab:pass1}. The substantive contribution of
calibration -- and especially of Calib-hier -- is therefore
\emph{adaptivity at lower cost}: Calib-hier matches Calib-model's
macro, and we detect no difference from Top-10 rich on macro
($+0.008$ in point estimate;
Appendix~\ref{sec:appendix-bootstrap}) at $\sim 31\%$ lower
mean prompt tokens (2258 vs 3280; Table~\ref{tab:multimodel}),
trading the static \texttt{rich}-at-$K{=}10$ default for a
deployment-aware $(K, v)$ choice without sacrificing accuracy or
heterogeneous subject performance.

\subsection{File System Anomaly}
\label{sec:fs_anomaly}
Pass@1 on the File System subject is anomalously low ($\leq$0.039) for
all retrieval-based methods, in contrast to Browser ($\geq$0.885), which has tools of
comparable schematic complexity. We traced the gap to a 72.7\%
retrieval-miss rate at pool sizes $\geq$64: the gold tool simply does
not appear in the retrieved top-$K$ window for any reasonable $K$. The
miss rate is driven by embedding-space distance between natural-language
queries (``Open the config file'') and tool identifiers
(\texttt{read\_text\_file}), exacerbated by the abundance of
ToolBench-derived file-handling distractors at pool 128/256. Since the
retrieval miss occurs upstream of presentation strategy, no
configuration in $\mathcal{C}$ can recover the gold tool; an
embedding-quality intervention (different model, query expansion) is
required.

\paragraph{Oracle-retrieval ablation.}
To upper-bound calibration's reach on FS under perfect retrieval, we
re-ran the FS evaluation with an Oracle Top-10 retriever -- the gold
tool is forced into the prompted Top-10 window when absent -- across
all 8 models, 4 pool sizes, both distractor strategies, and
$v{=}\texttt{concise}$ (256 generations). \textbf{Oracle Top-10
Pass@1 reaches $0.734$ on FS, vs. $0.031$ for fixed Top-10 at the
same configuration} ($\Delta{=}{+}0.703$; Recall@10 rises from
$0.281$ to $1.000$ by construction). The gain is uniform across
models ($\Delta \in [+0.625, +0.719]$, mean $+0.710$ over all
eight) and across pool sizes ($\Delta{=}{+}0.578$ at $P{=}32$;
$+0.734$/$+0.750$/$+0.750$ at $P{=}64$/$128$/$256$ where fixed
Top-10 Pass@1 collapses to $0.000$). This confirms that the FS
deficit is dominated by upstream retrieval miss rather than by
calibrated presentation: when retrieval is perfect, FS Pass@1
$=0.73$ -- comparable to Browser and Finance under calibration --
and the remaining $\sim$$0.27$ gap reflects standard tool-selection
noise within the prompted set, not a calibration failure. We retain
File System in the main table for completeness and report the
Oracle results here as the retriever-quality boundary the
calibration framework cannot cross
(config \texttt{fs\_oracle\_ablation.yaml};
\texttt{oracle\_vs\_fixed.csv}).

\subsection{Setting Comparison: Why the ``Inverse Relationship'' Weakens}
\label{sec:why_inverted}
An earlier pilot configuration of this study reported an ``inverse
relationship'' between baseline strength and benefit
($\rho=-0.77$, $n=6$), based on a mixed model lineup spanning weak
(Granite~3.3~8B, Granite~4.0~3B) and strong (Phi~4~14B,
Qwen~3-think~8B) tool-callers, with negative $\Delta$ on the strong
end (Appendix~\ref{sec:legacy_results}). In the main setting, the
deployment-grade lineup yields $\rho=-0.48$ ($n=8$, 95\% CI
$[-0.87, +0.36]$) -- a weaker, less certain trend -- and \emph{all
eight $\Delta$ values are non-negative}. Two methodological changes
appear to drive this difference: (i)~per-scenario (model, pool,
distractor) selection replaces per-domain selection, increasing
calibration's effective grain; and (ii)~calibration uses real
benchmark queries rather than synthetic-only data, reducing
distribution shift. The combined effect is non-negative gain on all
eight models in our lineup, versus four of six in the pilot.

\subsection{Selection-Objective Robustness}
\label{sec:obj_robust}
Our calibration uses function-name accuracy as the primary score
(Section~\ref{sec:selection_objective}), with tie-breakers on
arg-correctness, invalid-call rate, and latency. A natural concern is
that the latency tie-breaker artificially favours lower-$K$ configurations,
inflating apparent latency wins at the expense of accuracy. We test this
by re-running calibration with Pass@1 as the calibration selection
metric (\texttt{--metric pass\_1}, evaluated on $D_{\text{cal}}$,
\emph{not} $D_{\text{eval}}$) and comparing the chosen $(K^*, v^*)$
per scenario. Across the 64 evaluation scenarios, \textbf{38 (59.4\%)
selections are identical} under both objectives. Where they differ (26 scenarios),
function-name selection tends to prefer $K{=}10$ while Pass@1 selection
tends to prefer $K{=}3$ (19 of 26 disagreements are function-name
$K{=}10$ vs Pass@1 $K{=}3$; zero in the opposite direction). The mean
eval Pass@1 is $0.4544$ under function-name selection vs.\ $0.4447$
under Pass@1 selection -- function-name selection is
\textbf{better by $+0.010$}. The latency
tie-breaker, far from inflating wins, helps disambiguate among ties
without sacrificing accuracy.

\subsection{Gap to Post-hoc Oracle Upper Limit}
\label{sec:upper_limit}
For each scenario we can retrospectively pick the best $(K, v)$ on
the \emph{evaluation} partition; we call this oracle the
per-scenario post-hoc upper limit
(Table~\ref{tab:multimodel}). Across eight
models, the upper-limit mean Pass@1 is $0.484$; Calib-hier achieves
$0.462$, reaching \textbf{95.5\%} of the post-hoc oracle (the
per-scenario ablation Calib-unit reaches $93.9\%$). The remaining $0.022$
headroom for Calib-hier is concentrated on Llama~3.1~8B (gap $0.068$)
and DeepSeek-R1-Distill-8B (gap $0.047$). On Gemma~4 e4B the gap
shrinks to $0.000$ -- Calib-hier is essentially optimal. This tells
us where residual error lives: not in the framework's structure but
in the calibration's discriminative power on borderline scenarios, which
is exactly the territory the calibration-size ablation
(Appendix~\ref{sec:appendix-cal-ablation}) targets.

\subsection{Calib-hier: Details and Robustness}
\label{sec:hier_backoff}
Calib-hier addresses the bias--variance trade-off in
Table~\ref{tab:multimodel}: Calib-model $0.462 >$ Calib-unit $0.454$,
i.e.\ at $n_{\text{cal}}{=}16$ per-scenario selection lacks evidence
to reliably outperform per-model. For each scenario, Calib-hier keeps
the per-scenario choice $(K^*, v^*)_{\text{unit}}$ only if its
calibration fn-acc exceeds the per-model winner $(K^*, v^*)_{\text{model}}$
by more than the one-case threshold $\tau {=} 1/n_{\text{cal}} {=} 0.0625$;
otherwise it backs off to per-model. With this rule, \textbf{43 of 64
scenarios retain per-scenario} (42 trivially because $(K^*, v^*)_{\text{unit}} {=}
(K^*, v^*)_{\text{model}}$, and 1 unit -- Gemma~3 (pool~32, random) --
with a non-trivial 2-case lead) and 21 back off. The resulting macro
Pass@1 is $0.4622$, identical to Calib-model at this $n_{\text{cal}}$
to 3 decimals (the one non-trivial keep selects $(10, \texttt{rich})$
over $(3, \texttt{concise})$ but happens to yield identical Pass@1 on
this unit's eval cases).

\paragraph{Sign tests and CIs.}
Across the 64 evaluation scenarios, Calib-hier vs Top-10 (avg):
\textbf{54W/3T/7L}, $\Delta {=} +0.040$ Pass@1 with 95\% cluster
bootstrap CI $[+0.030, +0.050]$. vs Top-10 (rich): 30W/17T/17L,
$\Delta {=} +0.008$, CI $[-0.007, +0.024]$ (ties on macro). vs
Calib-glob: 7W/57T/0L, $\Delta {=} +0.013$, CI $[+0.005, +0.025]$. vs
Calib-unit: 12W/50T/2L, $\Delta {=} +0.008$, CI $[+0.001, +0.014]$
(the 50 ties cover the 43 scenarios where Calib-hier keeps the
per-scenario choice plus 7 backoff scenarios where the per-scenario
and per-model choices yield identical Pass@1 on eval).

\paragraph{Why Calib-hier and Calib-model agree at $n_{\text{cal}}{=}16$.}
The threshold sweep over $\tau$ exposes a discrete structure:
\begin{itemize}[topsep=2pt,itemsep=0pt,leftmargin=*]
\item $\tau {<} 0$ (always-keep): macro $0.4544$, equals Calib-unit.
\item $\tau {=} 0$ (strict positive lead): macro $0.4590$, keeps
53/64 per-scenario (11 non-trivial), backs off 11.
\item $\tau \in (0, 0.0625]$: macro $0.4622$, keeps 43/64, backs off 21.
\item $\tau {>} 0.0625$: macro $0.4622$, keeps 42/64 (trivial only).
\end{itemize}
The discontinuity at $\tau {=} 0.0625$ reflects the small absolute
size of $n_{\text{cal}}$: lead values are quantised in $1/16$
increments and lie predominantly at $\{0, 0.0625\}$. The
$\tau {=} 1/n_{\text{cal}}$ choice is principled (one-case noise floor)
but our sample size means it dominates the design.
Larger $n_{\text{cal}}$ could finer-grain the lead distribution and
permit Calib-hier to diverge from per-model. We test this directly at
$n_{\text{cal}}{=}24$ (Appendix~\ref{sec:appendix-cal-ablation}):
Calib-hier retains 44/64 scenarios (43 trivial + 1 non-trivial),
backs off on 20, and achieves macro $0.4622$ with $2258$ mean prompt
tokens -- bit-for-bit identical to Calib-hier at $n_{\text{cal}}{=}16$.
The same single Gemma~3 (pool~32, random) scenario is the only
non-trivial keep at both calibration sizes. Calibration-size
saturation at this inventory is therefore a phenomenon, not a
prediction. The cost--accuracy advantage of per-scenario (Calib-unit
at $2138$ tokens vs per-model at $2222$) suggests divergence on a larger
calibration inventory could also lower deployed prompt cost; we leave
the empirical sweep beyond $n_{\text{cal}}{=}24$ to future work.

\subsection{Practical Recommendation (superseded; final version in
the main text)}
The recommendation this development-cycle analysis originally
supported -- pre-compute description variants and calibrate
$(K^*, v^*)$ at some granularity -- \emph{did not survive} the
held-out evaluation: once the retriever is calibrated, $(K, v)$
selection gains at most $0.007$ observed over a fixed default, and most
of the variant gain proved to be an authoring artifact
(Section~\ref{sec:experiments}, RQ1b). The current recommendation
is the main text's: calibrate the retriever (no target-LLM
generations, helps
or is neutral for every model tested), fix $K{=}10$ with one
description set, and budget one local-LLM expansion call per novel
query at runtime. The paragraphs above are retained only as the
record of why the development-window evidence looked favourable to
$(K, v)$ calibration before the held-out test.

\end{document}